\documentclass[pdflatex,sn-mathphys-num]{sn-jnl}

\usepackage{graphicx}%
\usepackage{multirow}%
\usepackage{amsmath,amssymb,amsfonts}%
\usepackage{amsthm}%
\usepackage{mathrsfs}%
\usepackage[title]{appendix}%
\usepackage{xcolor}%
\usepackage{textcomp}%
\usepackage{manyfoot}%
\usepackage{booktabs}%
\usepackage{algorithm}%
\usepackage{algorithmicx}%
\usepackage{algpseudocode}%
\usepackage{listings}%
\usepackage{multirow}%
\usepackage{subcaption}%
\usepackage{bm}%
\usepackage{makecell}%

\theoremstyle{thmstyleone}%
\newtheorem{theorem}{Theorem}
\newtheorem{proposition}[theorem]{Proposition}%

\theoremstyle{thmstyletwo}%

\theoremstyle{thmstylethree}%
\newtheorem{definition}{Definition}%
\newtheorem{corollary}{Corollary}%
\newtheorem{lemma}{Lemma}%

\begin{document}

\title[Just-in-Time Physics Adaptation]{Just-in-Time Physics Adaptation: Regime-Adaptive PINNs}


\author[1,2]{\fnm{Lefei} \sur{Zhang}}\email{lefei001@e.ntu.edu.sg}

\author[2]{\fnm{Jian Cheng} \sur{Wong}}\email{wongj@a-star.edu.sg}

\author[2]{\fnm{Chin Chun} \sur{Ooi}}\email{ooicc@a-star.edu.sg}

\author[1,2]{\fnm{Yew-Soon} \sur{Ong}}\email{asysong@ntu.edu.sg}

\author*[2,1]{\fnm{Ivor W.} \sur{Tsang}}\email{ivor\_tsang@cfar.a-star.edu.sg}

\author[3,4]{\fnm{Masashi} \sur{Sugiyama}}\email{sugi@k.u-tokyo.ac.jp}

\affil[1]{\orgdiv{College of Computing and Data Science}, \orgname{Nanyang Technological University}, \orgaddress{\street{50 Nanyang Avenue}, \city{Singapore}, \postcode{639798}, \country{Singapore}}}

\affil[2]{\orgdiv{Center for Frontier AI Research, and Institute of Advanced Intelligence and Computing}, \orgname{Agency for Science, Technology and Research}, \orgaddress{\street{1\,Fusionopolis Way}, \city{Singapore}, \postcode{138632}, \country{Singapore}}}

\affil[3]{\orgdiv{Center for Advanced Intelligence Project}, \orgname{RIKEN}, \orgaddress{\street{1-4-1 Nihonbashi}, \city{Tokyo}, \postcode{103-0027}, \country{Japan}}}

\affil[4]{\orgdiv{Graduate School of Frontier Sciences}, \orgname{The University of Tokyo}, \orgaddress{\street{5-1-5 Kashiwanoha}, \city{Tokyo}, \postcode{277-8561}, \country{Japan}}}


\abstract{Physics-informed learning enforces governing equations as inductive biases in neural models, enabling data-efficient solution of differential equations.
In practice, many applications involve parameterized families of partial differential equations (PDEs) that share a common form yet span heterogeneous parameter regimes, requiring models to rapidly adapt and generalize to unseen parameter settings.
We study physics-informed meta-learning with just-in-time physics adaptation, where a task-specific linear output head is solved by ridge least squares, yielding a stable and differentiable closed-form adaptation.
A central challenge arises under \emph{multi-regime} task distributions: widely separated parameter regimes induce distinct solution structures and adaptation geometries, such that naive pooling can cause severe negative transfer.
We show that (i) training on a single regime naturally fails to transfer across regimes, and (ii) a single shared meta-learner trained jointly on multiple regimes can degrade on all regimes.
While mixture-of-experts is a natural regime-adaptive strategy, it requires explicit expert selection and tends to be brittle when regime boundaries are ambiguous or continuous.
To overcome these challenges, we propose a regime-adaptive physics-informed meta-learning framework that avoids expert selection and explicit regime clustering by conditioning the representation on a learned task embedding through a nonlinear fusion network, followed by just-in-time physics adaptation.
We further introduce two geometry-aware measures: PDE--constraint compatibility characterizes within-task PDE--constraint interaction, and adaptation-geometry divergence captures cross-task adaptation mismatch through the task-specific least-squares geometry.
Our extensive evaluations on various benchmark datasets demonstrate improved cross-regime generalization of the proposed regime-adaptive meta-learning framework and provide interpretable regime separation analyses and ablation studies.}




\maketitle

\vspace{-10mm}
\section{Introduction}
\label{sec:intro}
\vspace{-1mm}

Scientific machine learning seeks to integrate physical laws with AI models to obtain predictors that are accurate, data-efficient, and physically consistent~\citep{karniadakis2021physics, meng2025physics}.
Physics-informed neural networks (PINNs)~\citep{raissi2019physics, lu2021physics, yu2022gradient, meng2020composite, yang2021b, kharazmi2019variational, kharazmi2021hp} and operator-learning approaches~\citep{lu2019deeponet, li2020fourier, li2024physics} have shown promise for solving partial differential equations (PDEs).
Many real-world systems are not characterized by a single fixed equation instance: they require families of PDEs that share the same form but vary with task parameters (e.g., coefficients, source terms, boundary/initial conditions)~\citep{li2024physics}.
Learning to solve such parameterized families requires models that can rapidly adapt to new parameter settings and generalize beyond the specific instances observed during training.

Meta-learning offers a natural framework for this goal~\citep{bertinetto2018r2d2, lee2019meta, finn2017model}.
Rather than training a separate solver per PDE instance, meta-learning trains a shared representation that enables just-in-time physics adaptation to a new task using only a small amount of task-specific information.
In physics-informed meta-learning, this adaptation step can be implemented by solving a structured inner problem derived from the PDE constraints.
In particular, when the model is linear in a task-specific head, the inner step can be cast as a ridge least-squares problem, yielding a closed-form (or efficiently solvable) update that is stable and differentiable~\citep{amos2017optnet, agrawal2019differentiable}.
This physics-informed meta-learning provides an appealing alternative to gradient-based inner loops, and has become increasingly popular for fast adaptation in scientific settings~\citep{penwarden2023metalearning, psaros2022meta, iwata2023meta, qin2211meta}.

\begin{figure*}[t]
  \centering
  \captionsetup[subfigure]{font=small, justification=centering}

  \begin{subfigure}[t]{0.325\textwidth}
    \centering
    \includegraphics[width=\linewidth]{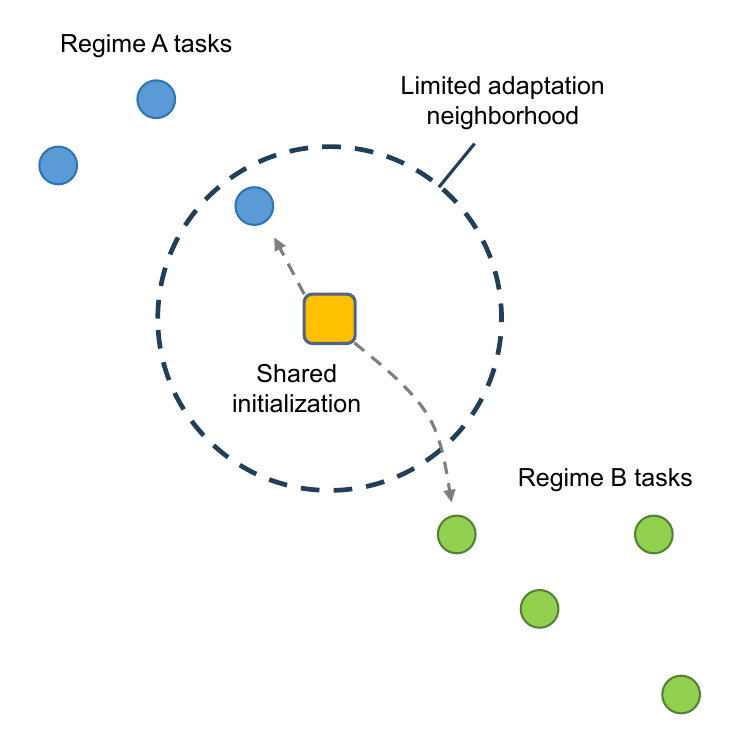}
    \caption{Vanilla meta-learning with shared initialization}
  \end{subfigure}
  \hfill
  \begin{subfigure}[t]{0.325\textwidth}
    \centering
    \includegraphics[width=\linewidth]{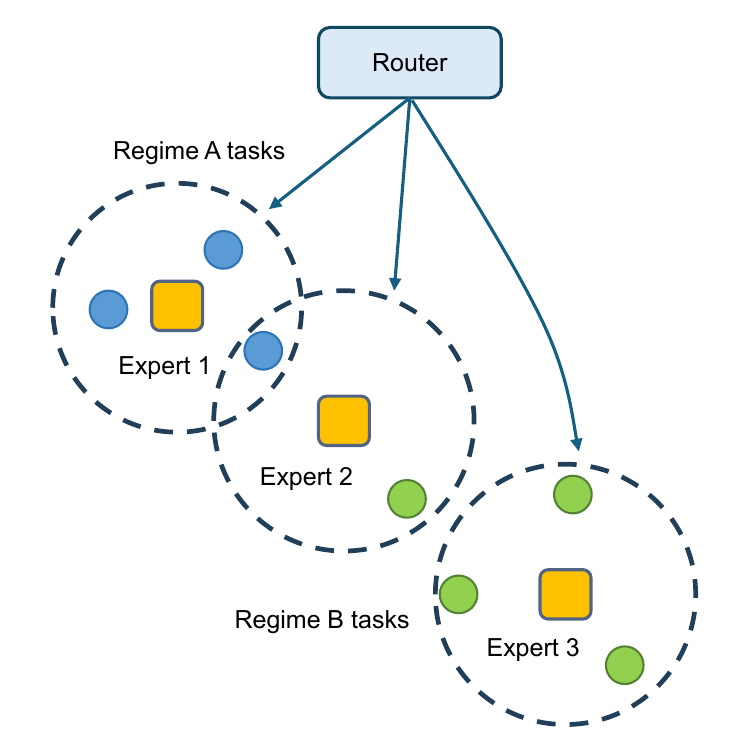}
    \caption{MoE meta-learning with learned task routing}
  \end{subfigure}
  \hfill
  \begin{subfigure}[t]{0.325\textwidth}
    \centering
    \includegraphics[width=\linewidth]{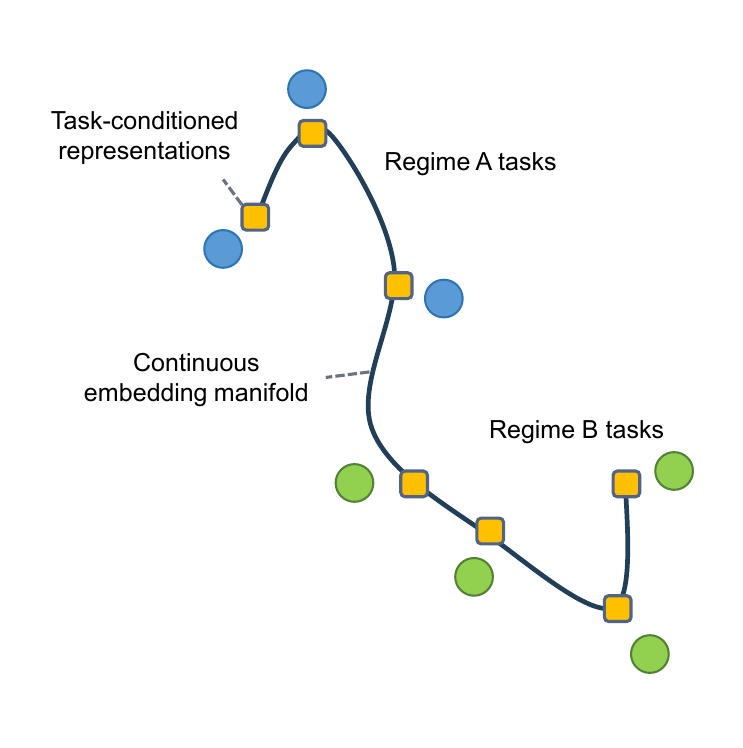}
    \caption{RAML with continuous task conditioning}
  \end{subfigure}

  \caption{Comparison of meta-learning approaches under two regimes. 
  (a) Vanilla meta-learning may be pulled toward a compromised solution and fail when the two regimes are highly dissimilar. 
  (b) MoE meta-learning uses a router to select or combine pre-specified experts, enabling specialization while relying on routing and expert-assignment.
  (c) Regime-adaptive meta-learning (RAML) continuously conditions a shared model on learned task embeddings, inducing regime-aware representations.}
  \label{fig:introduction}
  \vspace{-5mm}
\end{figure*}

Despite these advantages, a key challenge remains: parameterized PDE families frequently exhibit \emph{multi-regime} behavior.
As shown in Fig.~\ref{fig:introduction},
in such cases, a single meta-learner is forced to compromise across incompatible tasks, leading to negative transfer and poor cross-regime generalization~\citep{vuorio2019multimodal, jerfel2019reconciling, yu2020gradient}.
We present this phenomenon with a two-regime Helmholtz toy problem: 
a meta-learner trained on a single regime achieves good in-regime generalization but generalizes poorly to a distant regime. 
Moreover, a single meta-learner trained jointly on the combined task distribution exhibits degraded performance on both regimes, revealing strong interference between regimes and negative transfer caused by incompatible task geometries~\citep{yu2020gradient, liu2021conflict, chen2018gradnorm}.
A common response to multi-regime learning is to introduce multiple specialized models, e.g., mixture-of-experts (MoE), and assign tasks to experts.
While effective under a clear regime structure, MoE requires selecting the number of experts, learning a reliable routing mechanism, and preventing routing collapse or severe imbalance.
Moreover, MoE relies on a convex combination over expert predictions or features, and the coupled optimization between experts and routing often necessitates auxiliary balancing objectives, capacity constraints, or expectation-maximization-style/alternating updates~\citep{shazeer2017outrageously, fedus2022switch, zhou2022mixture, lepikhin2020gshard, jacobs1991adaptive, jordan1994hierarchical, xu1994alternative}.
In scientific applications where regime boundaries are ambiguous or not cleanly separable, hard partitioning may be brittle: inappropriate assignments can reduce the effective supervision received by each expert and degrade performance.

To overcome these limitations, we propose a regime-adaptive physics-informed meta-learning framework that avoids explicit expert selection.
Our key idea is to encode task information into the representation and fuse it with coordinate features through a nonlinear mapping, enabling a single meta-learned model to express task-dependent behaviors smoothly across regimes. Concretely, our Regime-Adaptive Meta-Learning network (RAML) consists of (i) a coordinate feature extractor, (ii) a task encoder that maps task descriptors to an embedding vector, and (iii) a fusion network that produces task-conditioned features used by a just-in-time physics adaptation inner solver.
This design retains the efficiency of closed-form least-squares adaptation while removing the need to pre-specify the number of regimes or clusters of tasks.
From a modeling perspective, RAML can be viewed as a generalized and soft alternative to MoE. Feature-level MoE methods construct representations from a finite set of expert components through learned routing weights, while our nonlinear fusion captures higher-order interactions between coordinate and task information and provides a more expressive task-conditioned representation.
To analyze the resulting adaptation geometry, we introduce two complementary quantities. First, a geometry-aware PDE--constraint (PDE--C) compatibility measure characterizes the alignment between the PDE-induced and constraint-induced components of the adapted solution within each task. Negative compatibility indicates geometric opposition, whereas positive compatibility indicates alignment. We relate this quantity to the optimal adaptation objective and to a conditional lower bound on test error. Second, we introduce an adaptation-geometry divergence that compares the complete quadratic adaptation landscapes of two tasks through both their task-specific curvature matrices and adapted optima. This divergence provides a representation-dependent diagnostic of cross-task and cross-regime adaptation mismatch. Together, the two quantities characterize complementary within-task and cross-task aspects of physics-informed adaptation geometry.

In summary, our main contributions are:
\begin{itemize}
\item We study negative transfer in physics-informed meta-learning under a multi-regime parameterized PDE family and show that a single shared representation can suffer substantial performance degradation when heterogeneous regimes are learned jointly.
\item We introduce a geometry-aware PDE--C compatibility measure that characterizes the within-task interaction between PDE- and constraint-induced adaptation components. We further relate this compatibility to the optimal adaptation objective and, under additional assumptions, to a conditional lower bound on prediction error.
We develop a geometry-aware analysis of task-specific physics adaptation. Within each task, we introduce a PDE--C compatibility measure that characterizes the interaction between PDE- and constraint-induced adaptation components. Across tasks, we introduce an adaptation-geometry divergence that provides a diagnostic of cross-task and cross-regime mismatch.
\item We propose RAML, a regime-adaptive physics-informed meta-learning framework with just-in-time physics adaptation that avoids explicit expert selection and regime clustering; we position it as a soft, nonlinear generalization of MoE-style fusion.
\item We conduct extensive experiments on four multi-regime ordinary differential equation (ODE)/PDE benchmarks, demonstrating strong cross-regime generalization ability.
\end{itemize}

\vspace{-1mm}

\vspace{-3mm}
\section{Related Work}
\label{sec:related}
\vspace{-1mm}

\noindent{\bf{Negative transfer under multi-regime PDE families}.}
Meta-learning has been explored for physics-informed solvers, including interface conditions~\citep{penwarden2023metalearning}, gradient-based acceleration of PINN training~\citep{qin2211meta}, problem representations for new PDE instances~\citep{iwata2023meta}, and meta-learned PINN objectives~\citep{psaros2022meta}. 
A persistent challenge in meta-learning and multi-task learning is that task distributions are often heterogeneous or multimodal. 
When different modes induce conflicting learning signals, a single shared learner may suffer from \emph{negative transfer}. 
Prior work in general meta-learning has studied multimodality through mode-aware priors, modulation mechanisms, and analyses of cross-mode interference~\citep{vuorio2019multimodal,jerfel2019reconciling,abdollahzadeh2021revisit}. 
In scientific applications, parameterized PDE families can exhibit pronounced regime shifts caused by widely separated parameter ranges, different initial/boundary conditions, stiffness, or qualitatively different solution patterns~\citep{li2020fourier, lu2019deeponet, takamoto2022pdebench, goswami2022deep, wang2021understanding}. However, regime-induced interference remains comparatively underexplored in physics-informed learning for parameterized PDEs. 
This work isolates this negative-transfer phenomenon in controlled PDE benchmarks and proposes a regime-adaptive model that mitigates interference through continuous task embeddings, without requiring explicit regime labels or hard expert routing.

\noindent{\bf{Physics-informed learning for parameterized PDEs}.}
Many scientific applications involve \emph{families} of PDEs whose solutions vary with task-specific coefficients, forcing terms, or boundary and initial conditions~\citep{takamoto2022pdebench,cho2024parameterized}.
Operator-learning methods such as deep operator networks  (DeepONets)~\citep{lu2019deeponet}, Fourier neural operator (FNO)~\citep{li2020fourier}, and physics-informed neural operator (PINO)~\citep{li2024physics} provide a powerful framework by learning global solution operators over PDE families.
These methods are most effective when sufficiently many paired solution fields are available across the parameter space, but such dense data can be expensive to obtain in real-world scientific applications, where each parameter setting may require costly simulation, laboratory measurement, or high-fidelity sensing. Our problem focuses on scarce task observations under regime-separated task distributions. 
Task-conditioned PINN methods are therefore closer to our formulation, as they inject PDE or task information into the solution network. 
For example, parameterized physics-informed
neural networks (P$^2$INNs)~\citep{cho2024parameterized} take physical parameters as additional inputs, feature-wise linear modulation (FiLM)-based models~\citep{perez2018film} modulate hidden features through task-dependent affine transformations, and HyperPINNs~\citep{de2021hyperpinn} use hypernetworks to generate task-specific model parameters. 
These methods provide strong conditional baselines for parameterized PDE learning, but they are typically trained over the full task distribution without explicitly modeling regime structure or mitigating negative transfer.

\noindent{\bf{Mixture-of-experts}.}
Mixture-of-experts (MoE) models offer a natural conditional-computation mechanism for handling heterogeneity by routing inputs or tasks to specialized experts~\citep{shazeer2017outrageously,fedus2022switch}.
Related multi-task architectures include multi-gate MoE (MMoE)~\citep{ma2018modeling}, which learns task-specific gates over shared experts, progressive layered extraction (PLE)~\citep{tang2020progressive}, which separates shared and task-specific representations, and SoftMoE~\citep{puigcerversparse}, which uses soft expert assignment to improve differentiability.
MoE ideas have also been explored in physics-informed settings~\citep{bischof2022mixture}, where different experts can specialize to different solution behaviors or physical regimes.
While MoE-based methods are closely related to reducing interference across heterogeneous tasks, they introduce additional design choices such as the number of experts, routing strategy, load balancing, and expert specialization.
They can also be brittle when regimes are not cleanly separable, leading to expert imbalance, routing collapse, or discontinuous transitions between experts~\citep{fedus2022switch}.
In contrast, our method uses a single task-conditioned physics-informed model with learned continuous task embeddings, enabling smooth regime-aware adaptation without explicit expert selection.

\vspace{-1mm}
\section{Method}
\vspace{-1mm}

In this section, we study a general parametric PDE system parameterized by $\tau$, posed on $\Omega \subset \mathbb{R}^d$ with boundary $\partial\Omega$, over $t\in[0,T]$, whose state is denoted by $u(x,t;\tau)$:

\vspace{-2mm}

\begingroup 
\setlength{\abovedisplayskip}{0pt} 
\setlength{\belowdisplayskip}{3pt} 
\setlength{\abovedisplayshortskip}{0pt} 
\setlength{\belowdisplayshortskip}{3pt}

\begin{subequations}\label{eq:problem}
\begin{alignat}{3}
{\text{PDE: }} &
\mathcal{N}_{\tau}\!\left[u(x,t;\tau)\right] & ={} & h(x,t;\tau), &
\qquad & x\in\Omega, t\in[0,T], \label{eq:problem-pde} \\
{\text{Initial condition: }}  &
u(x,t=0;\tau)                                    & ={} & u_0(x;\tau),  &
\qquad & x\in\Omega, \label{eq:problem-ic} \\
{\text{Boundary condition: }}  &
\mathcal{B}_\tau\!\left[u(x,t;\tau)\right]            & ={} & g(x,t;\tau),  &
\qquad & x\in\partial\Omega, t\in[0,T], \label{eq:problem-bc}
\end{alignat}
\end{subequations}
\endgroup
\par\noindent
where the differential operator $\mathcal{N}_{\tau}$ involves temporal and spatial partial derivatives, $h(x,t;\tau)$ is the source term, $u_0(x;\tau)$ is the initial state, and $g(x,t;\tau)$ is the boundary target. 
The task descriptor $\tau$ may parameterize the differential operator, source term, and initial or boundary conditions; when a quantity is shared across tasks, its explicit dependence on \(\tau\) is omitted.
Let $\mathcal D_f=\{(x_f^{(n)},t_f^{(n)})\}_{n=1}^{N_f}\subset \Omega\times[0,T]$ be PDE collocation points,
$\mathcal D_0=\{x_0^{(n)}\}_{n=1}^{N_0}\subset\Omega$ be initial points,
and $\mathcal D_b=\{(x_b^{(n)},t_b^{(n)})\}_{n=1}^{N_b}\subset \partial\Omega\times(0,T)$ be boundary points. 

To meta-learn the parametric PDE family, we learn a shared feature representation $\phi_\theta$ and consider a task-specific base learner $w\in\mathbb{R}^H$ based on ridge least-squares, whose adapted value for task $\tau$ is denoted by $w^\star(\tau;\theta)$, such that
$u_{w,\theta}(x,t;\tau) := \phi_\theta(x,t)^\top w$, where $^\top$ denotes the transpose.
We first consider the case in which the PDE operator $\mathcal N_\tau$ is linear in $u$, so that
$\mathcal N_\tau\!\left[u_{w,\theta}\right](x,t)
=
\big(\mathcal N_\tau[\phi_\theta](x,t)\big)^\top w.
$
The task-specific inner adaptation is then defined by

\vspace{-2mm}
\begingroup 
\setlength{\abovedisplayskip}{0pt} 
\setlength{\belowdisplayskip}{3pt} 
\setlength{\abovedisplayshortskip}{0pt} 
\setlength{\belowdisplayshortskip}{3pt}

\begin{equation}
\label{eq:obj_meta}
w^\star(\tau;\theta)
=
\arg\min_{w\in\mathbb{R}^H}
\|A_{\mathrm{PDE}}(\tau;\theta)w-b_{\mathrm{PDE}}(\tau)\|_2^2
+\lambda\|A_{\mathrm{C}}(\tau;\theta)w-b_{\mathrm{C}}(\tau)\|_2^2
+\mu\|w\|_2^2,
\end{equation}
\endgroup
where $\lambda\geq0$ controls the constraint contribution and $\mu>0$ is the ridge regularization coefficient.
We define the stacking operator $[\cdot]_{\mathcal D}$ by
$[q]_{\mathcal D}:=[q(z^{(1)}),\ldots,q(z^{(N)})]^\top$ for $\mathcal D=\{z^{(n)}\}_{n=1}^N$, and 
$
A_{\mathrm{PDE}}(\tau;\theta) := [\mathcal N_\tau[\phi_\theta]]_{\mathcal D_f}\in\mathbb R^{N_f\times H}$, and $
b_{\mathrm{PDE}}(\tau) := [h(\cdot;\tau)]_{\mathcal D_f}\in\mathbb R^{N_f}
$.
Similarly, for the initial conditions, we define 
$A_{\mathrm{IC}}(\tau;\theta) := [\phi_\theta(\cdot,0)]_{\mathcal D_0},
b_{\mathrm{IC}}(\tau) := [u_0(\cdot;\tau)]_{\mathcal D_0}$, and for boundary conditions, $
A_{\mathrm{BC}}(\tau;\theta) := [\mathcal B_\tau[\phi_\theta]]_{\mathcal D_b},
b_{\mathrm{BC}}(\tau) := [g(\cdot;\tau)]_{\mathcal D_b}$.
We stack the constraint system as $A_{\mathrm{C}}(\tau;\theta):=[A_{\mathrm{IC}}(\tau;\theta),A_{\mathrm{BC}}(\tau;\theta)]^\top$ and $b_{\mathrm{C}}(\tau):=[b_{\mathrm{IC}}(\tau),b_{\mathrm{BC}}(\tau)]^\top$.

Since Eq.~\eqref{eq:obj_meta} is ridge regression, the minimizer admits a closed-form solution:

\vspace{-2mm}
\begingroup 
\setlength{\abovedisplayskip}{0pt} 
\setlength{\belowdisplayskip}{3pt} 
\setlength{\abovedisplayshortskip}{0pt} 
\setlength{\belowdisplayshortskip}{3pt}

\begin{equation}
\label{eq:w_opt}
w^\star(\tau;\theta) = G(\tau;\theta)^{-1} r(\tau;\theta),
\end{equation}
\endgroup
where $G(\tau;\theta) := A_{\mathrm{PDE}}(\tau;\theta)^\top A_{\mathrm{PDE}}(\tau;\theta)+\lambda A_{\mathrm{C}}(\tau;\theta)^\top A_{\mathrm{C}}(\tau;\theta)+\mu I$ is the task-specific curvature matrix of the ridge least-squares objective in $w$-space, 
$r(\tau;\theta) := r_{\mathrm{PDE}}(\tau;\theta) + r_{\mathrm{C}}(\tau;\theta)$ is the combined force, 
$r_{\mathrm{PDE}}(\tau;\theta) := A_{\mathrm{PDE}}(\tau;\theta)^\top b_{\mathrm{PDE}}(\tau)$, and
$r_{\mathrm{C}}(\tau;\theta) := \lambda A_{\mathrm{C}}(\tau;\theta)^\top b_{\mathrm{C}}(\tau)$ are the forces induced by the PDE and constraint targets, respectively. By construction, $G(\tau;\theta)$ is symmetric positive definite (SPD), hence invertible.
$G(\tau;\theta)^{-1}$ acts as a task-dependent conditioner that maps these forces to the adapted coefficients $w^\star(\tau;\theta)$.
In particular, $w^\star(\tau;\theta)=w^\star_{\mathrm{PDE}}(\tau;\theta)+w^\star_{\mathrm{C}}(\tau;\theta) =G(\tau;\theta)^{-1}r_{\mathrm{PDE}}(\tau;\theta) + G(\tau;\theta)^{-1}r_{\mathrm{C}}(\tau;\theta)$ allows us to characterize how the PDE- and constraint-induced components interact under the geometry induced by the learned representation.
Importantly, the induced adaptation geometry and the PDE--C compatibility introduced below are representation-dependent, as $A_{\mathrm{PDE}}$, $A_{\mathrm C}$, $G$, and the corresponding forces are all determined by the learned representation $\phi_\theta$.
For notational simplicity, we suppress the explicit dependence on $\theta$ when the underlying trained representation is clear from context; similarly, we suppress the dependence on $\tau$ when the task under consideration is unambiguous.
The same just-in-time least-squares principle extends naturally to a broad class of nonlinear PDEs via iterative linearization.

This standard meta-learning paradigm assumes tasks are drawn from a distribution that is sufficiently \emph{coherent} so that a shared initialization can be adapted to any task with limited updates~\citep{finn2017model}. However, in parameterized PDE families, tasks can be multi-regime; e.g., parameter groups induce qualitatively different solution behaviors, producing a multi-modal task distribution. With a single meta-learner, the learned bias is pulled toward a compromise across regimes; when regimes are far apart, limited adaptation cannot reach both modes, leading to degraded performance~\citep{vuorio2019multimodal, jerfel2019reconciling, yu2020gradient}.

\vspace{-1mm}
\subsection{Adaptation geometry under multi-regime task distributions}
\vspace{-1mm}

We consider a family of PDE tasks indexed by $\tau \sim p(\tau)$, where each task corresponds to a PDE instance.
When the task distribution is \emph{multi-regime}:
\vspace{-2mm}
\begingroup 
\setlength{\abovedisplayskip}{0pt} 
\setlength{\belowdisplayskip}{3pt} 
\setlength{\abovedisplayshortskip}{0pt} 
\setlength{\belowdisplayshortskip}{3pt}

\begin{equation}
p(\tau) = \sum_{r=1}^{R} \pi_r\, p_r(\tau),
\qquad \pi_r \ge 0,\ \sum_{r=1}^{R}\pi_r = 1, \nonumber
\end{equation}
\endgroup
\par\noindent
where each component $p_r$ represents a regime in task space. 
For the standard meta-learning approach, a single meta-learner must learn a shared representation supporting just-in-time physics adaptation across all regimes. This paradigm implicitly assumes the task distribution is sufficiently coherent such that a single shared bias can serve all tasks; when regimes induce incompatible adaptation geometries or update directions, this shared representation is forced into a compromise, leading to negative transfer~~\citep{vuorio2019multimodal, jerfel2019reconciling}.
To analyze one source of difficulty in the resulting adaptation problem, we examine the interaction between the PDE-induced and constraint-induced components $w^\star_\mathrm{PDE}(\tau)$ and $w^\star_\mathrm{C}(\tau)$ within each task. Since adaptation is modulated by the task-specific curvature geometry $G(\tau)$, Euclidean cosine similarity may mischaracterize their agreement~\citep{amari1998natural}, motivating a metric-aware cosine similarity measure.

\vspace{-5mm}

\begin{definition}[$G$-inner Product]

For an SPD matrix $G$, define the $G$-inner product:
\begin{equation}
\langle a,b\rangle_{G} := a^\top G b, \nonumber
\label{eq:G_inner_product}
\end{equation}
and the corresponding norm:

\vspace{-2mm}
\begin{equation}
    \|a\|_{G} := \sqrt{a^\top G a}. \nonumber
\end{equation}
\end{definition}

\vspace{-10mm}

\begin{definition}[$G$-cosine Similarity]
For an SPD matrix $G$, define the $G$-cosine similarity:
\begin{equation}
\cos_{G}(a,b):=
\frac{\langle a,b\rangle_{G}}{\|a\|_{G}\,\|b\|_{G}}
\in[-1,1]. \nonumber
\label{eq:cosG_def}
\end{equation}
\end{definition}

\vspace{-10mm}
\begin{lemma}[Negative $G$-cosine in the $G$-geometry]
\label{prop:neg_G-cosine}
Let $G$ be symmetric positive definite, and let
$a,b\in\mathbb{R}^H$ be nonzero. If $\cos_G(a,b)<0$, then 
\begin{equation}
    \|a+b\|_G < \|a\|_G + \|b\|_G, \nonumber
\end{equation}
and, more strongly, 
\begin{equation}
\|a+b\|_G^2 < \|a\|_G^2 + \|b\|_G^2. \nonumber
\label{eq:destructive_interference}
\end{equation}
Moreover, the $G$-projection of $a$ onto $b$ satisfies
\begin{equation}
\mathrm{proj}^{(G)}_{b}(a)
:=\frac{\langle a,b\rangle_G}{\langle b,b\rangle_G}\,b,
\qquad
\text{with}\qquad
\frac{\langle a,b\rangle_G}{\langle b,b\rangle_G} < 0, \nonumber
\label{eq:g_projection_negative}
\end{equation}
showing that the component of $a$ along $b$ is negative in the $G$-geometry.
\end{lemma}
\vspace{-4mm}

For a task \(\tau\) under the learned representation \(\phi_\theta\), let
$G_\tau^\theta:=G(\tau;\theta),
r_{\mathrm{PDE},\tau}^\theta:=r_{\mathrm{PDE}}(\tau;\theta),
r_{\mathrm C,\tau}^\theta:=r_{\mathrm C}(\tau;\theta).$
The PDE- and constraint-induced components of the optimal adaptation are
$w_{\mathrm{PDE},\tau}^{\star,\theta}
=
(G_\tau^\theta)^{-1}r_{\mathrm{PDE},\tau}^\theta,
w_{\mathrm C,\tau}^{\star,\theta}
=
(G_\tau^\theta)^{-1}r_{\mathrm C,\tau}^\theta.$

\vspace{-5mm}
\begin{definition}[PDE--C Compatibility]
We define the representation-dependent within-task PDE--C compatibility as

$$
C_\theta(\tau)
:=
\cos_{G_\tau^\theta}
\left(
w_{\mathrm{PDE},\tau}^{\star,\theta},
w_{\mathrm C,\tau}^{\star,\theta}
\right).
$$

The quantity is defined whenever both induced components have nonzero \(G_\tau^\theta\)-norm. Positive compatibility indicates that the PDE- and constraint-induced components are aligned under the task-specific adaptation geometry, whereas negative compatibility indicates geometric opposition. We suppress the dependence on \(\theta\) when the underlying learned representation is clear.
\end{definition}
\vspace{-5mm}

\vspace{-5mm}
\begin{lemma}[Force--geometry equivalence]
\label{prop:force_geometry_equivalence}
For a task $\tau$, the within-task PDE--C compatibility can be equivalently written as the cosine similarity between the PDE and constraint forcing terms under the inverse adaptation geometry:
\begin{equation}
C_\theta(\tau)
=
\cos_{(G_\tau^\theta)^{-1}}
\left(
r_{\mathrm{PDE},\tau}^\theta,
r_{\mathrm C,\tau}^\theta
\right).
\label{eq:force_geometry_equiv}
\end{equation}
\end{lemma}
\vspace{-5mm}

\vspace{-5mm}
\begin{proposition}[Compatibility-controlled optimal adaptation objective]
\label{prop:compatibility_objective}
For a task $\tau$, let
$w^\star = w^\star_{\mathrm{PDE}} +
w^\star_{\mathrm{C}},$
where
$w^\star_{\mathrm{PDE}} = G^{-1}r_{\mathrm{PDE}},$
and 
$w^\star_{\mathrm{C}} = G^{-1}r_{\mathrm{C}}.$
Assume that $w^\star_{\mathrm{PDE}}$ and $w^\star_{\mathrm{C}}$ are nonzero, and define
$\alpha_\tau :=
\left\|w^\star_{\mathrm{PDE}}\right\|_G,$
$\beta_\tau :=
\left\|w^\star_{\mathrm{C}}\right\|_G,$
and
$B_\tau :=
\left\|b_{\mathrm{PDE}}\right\|_2^2 +
\lambda \left\|b_{\mathrm{C}}\right\|_2^2.
$
Then the minimum value of the ridge least-squares adaptation objective in Eq.~\eqref{eq:obj_meta} satisfies
$$
\mathcal J_\tau(w^\star)
=
B_\tau
-
\alpha_\tau^2
-
\beta_\tau^2
-
2\alpha_\tau\beta_\tau C_\theta(\tau).
$$
Thus, for fixed $\alpha_\tau$ and $\beta_\tau$, lower compatibility increases the optimal adaptation objective through the interaction term. Relative to $C_\theta(\tau)=0$, negative compatibility incurs the interaction penalty
$$
\Delta_{\mathrm{neg}}(\tau)
=
2\alpha_\tau\beta_\tau
\left|C_\theta(\tau)\right|,
\qquad
C_\theta(\tau)<0.
$$
Relative to perfect alignment $C_\theta(\tau)=1$, the corresponding penalty is
$$
\Delta_{\mathrm{PC}}(\tau)
=
2\alpha_\tau\beta_\tau
\left(1-C_\theta(\tau)\right).
$$
\end{proposition}
\vspace{-5mm}

For a fixed task and learned representation, and holding \(\alpha_\tau\) and \(\beta_\tau\) fixed, lower PDE–C compatibility increases the adaptation objective.

\vspace{-5mm}
\begin{corollary}[Compatibility-dependent prediction-error lower bound]
\label{cor:compatibility_error_bound}
For a task $\tau$, define the physics--constraint system
$\bar A_\tau:=[A_{\mathrm{PDE}}(\tau),\sqrt{\lambda}\,A_{\mathrm{C}}(\tau)]^\top$, $\bar b_\tau:=[b_{\mathrm{PDE}}(\tau),
\sqrt{\lambda}\,b_{\mathrm{C}}(\tau)]^\top$.
Assume realizability, i.e., there exists an ideal coefficient vector
$w_\tau^\dagger$ satisfying
\[
\bar A_\tau w_\tau^\dagger
=
\bar b_\tau.
\]
Let $\Phi_\tau^{\mathrm{test}}$ denote the task-conditioned feature matrix
evaluated at $N_{\mathrm{test}}$ test points, and define the test error as
\[
E_\tau^{\mathrm{test}}
:=
\frac{1}{N_{\mathrm{test}}}
\left\|
\Phi_\tau^{\mathrm{test}}
\left(
w^\star(\tau)-w_\tau^\dagger
\right)
\right\|_2^2.
\]
Assume further that the test feature map is sufficiently well conditioned,
such that
\[
\frac{1}{N_{\mathrm{test}}}
\left\|
\Phi_\tau^{\mathrm{test}} v
\right\|_2^2
\ge
\gamma_\tau \|v\|_2^2
\]
for some $\gamma_\tau>0$ and for all coefficient differences $v$ under
consideration. Then
\[
E_\tau^{\mathrm{test}}
\ge
\frac{\gamma_\tau}{\|\bar A_\tau\|_2^2}
\left[
B_\tau
-
\alpha_\tau^2
-
\beta_\tau^2
-
2\alpha_\tau\beta_\tau C_\theta(\tau)
-
\mu\|w^\star(\tau)\|_2^2
\right].
\]
Consequently, for a fixed task and learned representation, and holding
the remaining quantities fixed, a decrease in the within-task PDE--C
compatibility increases this prediction-error lower bound at rate
\[
\frac{
2\gamma_\tau\alpha_\tau\beta_\tau
}{
\|\bar A_\tau\|_2^2
}.
\]
This conditional result does not imply a universal monotonic relation
between compatibility and prediction error across independently learned
representations, since the feature geometry, component magnitudes, and
representational approximation error may change.
\end{corollary}
\vspace{-5mm}

While $C_\theta(\tau)$ characterizes the interaction between the PDE- and constraint-induced components within an individual task, it does not measure the discrepancy between two task adaptation problems. To characterize cross-task mismatch, we compare the quadratic adaptation landscapes induced by different tasks under the same representation.
For a task $\tau$, the ridge least-squares objective in Eq.~\eqref{eq:obj_meta} can be written as

\vspace{-2mm}
\begingroup 
\setlength{\abovedisplayskip}{0pt} 
\setlength{\belowdisplayskip}{3pt} 
\setlength{\abovedisplayshortskip}{0pt} 
\setlength{\belowdisplayshortskip}{3pt}

\begin{equation}
\mathcal J_\tau(w)=w^\top G_\tau w - 2r_\tau^\top w + B_\tau,
\end{equation}
\endgroup
where $r_\tau=r_{\mathrm{PDE},\tau}+r_{\mathrm C,\tau}$.
Since $w_\tau^\star=G_\tau^{-1}r_\tau$, 

\vspace{-2mm}
\begingroup 
\setlength{\abovedisplayskip}{0pt} 
\setlength{\belowdisplayskip}{3pt} 
\setlength{\abovedisplayshortskip}{0pt} 
\setlength{\belowdisplayshortskip}{3pt}

\begin{equation}
\mathcal J_\tau(w)=\mathcal J_\tau(w_\tau^\star)+(w-w_\tau^\star)^\top G_\tau(w-w_\tau^\star).
\label{eq:adaptation_landscape}
\end{equation}
\endgroup
Equivalently, $\mathcal J_\tau(w)-\mathcal J_\tau(w_\tau^\star)=\|w-w_\tau^\star\|^2_{G_\tau}$. Hence, the task-specific adaptation landscape is characterized by both its optimum $w_\tau^\star$ and its geometry $G_\tau$.
To obtain a normalized representation of this quadratic landscape, we associate each task with the auxiliary Gaussian
$q_\theta(w|\tau):=\mathcal N\left(w_\tau^\star,G_\tau^{-1}\right),$
which is proportional to
$\exp\left[-\frac{1}{2}\left(\mathcal J_\tau(w)-\mathcal J_\tau(w_\tau^\star)\right)\right].$
This auxiliary distribution is introduced to represent the geometry of the quadratic adaptation problem.
\vspace{-5mm}
\begin{definition}[Adaptation-geometry divergence]
\label{def:adaptation_geometry_divergence}
For two tasks $\tau_i$ and $\tau_j$ represented under the same learned representation $\phi_\theta$, we define their adaptation-geometry divergence as the symmetrized KL divergence
\begin{equation}
D_{\mathrm{AG},\theta}(\tau_i,\tau_j)
:=
\frac{1}{2}
\left[
D_{\mathrm{KL}}
\left(
q_\theta(w|\tau_i)
|
q_\theta(w|\tau_j)
\right)
+
D_{\mathrm{KL}}
\left(
q_\theta(w|\tau_j)
|
q_\theta(w|\tau_i)
\right)
\right].
\label{eq:adaptation_geometry_divergence}
\end{equation}
\end{definition}
\vspace{-5mm}

\vspace{-5mm}
\begin{proposition}[Closed-form adaptation-geometry divergence]
\label{prop:adaptation_geometry_divergence}
Let $w_i^\star,w_j^\star\in\mathbb R^H$ denote the adapted coefficients of tasks $\tau_i$ and $\tau_j$, with SPD adaptation matrices $G_i$ and $G_j$, respectively. Define
$\Delta w_{ij}:=w_i^\star-w_j^\star.$
Then
\begin{equation}
D_{\mathrm{AG},\theta}(\tau_i,\tau_j)
=
\frac{1}{4}
\Big[
\operatorname{tr}
\left(
G_jG_i^{-1}
+
G_iG_j^{-1}
\right)
-2H
+
\Delta w_{ij}^\top
(G_i+G_j)
\Delta w_{ij}
\Big].
\label{eq:adaptation_geometry_closed}
\end{equation}
Moreover,
$
D_{\mathrm{AG},\theta}(\tau_i,\tau_j)\geq0,
D_{\mathrm{AG},\theta}(\tau_i,\tau_j)
=
D_{\mathrm{AG},\theta}(\tau_j,\tau_i),
$
and the divergence is zero if and only if $G_i=G_j$ and $w_i^\star=w_j^\star$.

\end{proposition}
\vspace{-5mm}

The divergence can be separated into
$
D_{\mathrm{AG},\theta}(\tau_i,\tau_j)
=
D_{\mathrm{geom},\theta}(\tau_i,\tau_j)
+
D_{\mathrm{opt},\theta}(\tau_i,\tau_j),
$
where
$
D_{\mathrm{geom},\theta}(\tau_i,\tau_j)
=
\frac{1}{4}
\left[
\operatorname{tr}
\left(
G_jG_i^{-1}
+
G_iG_j^{-1}
\right)
-2H
\right]
$
measures the discrepancy between the two adaptation geometries, and
$
D_{\mathrm{opt},\theta}(\tau_i,\tau_j)
=
\frac{1}{4}
\Delta w_{ij}^\top
(G_i+G_j)
\Delta w_{ij}
$
measures the discrepancy between their task-specific adaptation optima.

\vspace{-5mm}
\begin{definition}[Mean adaptation-geometry divergence]
\label{def:mean_adaptation_geometry_divergence}
For two task sets $\mathcal T$ and $\mathcal S$ under a common learned representation $\phi_\theta$, we define
\begin{equation}
\bar D_{\mathrm{AG},\theta}
(\mathcal T,\mathcal S)
:=
\frac{1}{|\mathcal T||\mathcal S|}
\sum_{\tau_i\in\mathcal T}
\sum_{\tau_j\in\mathcal S}
D_{\mathrm{AG},\theta}(\tau_i,\tau_j).
\label{eq:mean_adaptation_geometry_divergence}
\end{equation}
For within-set comparisons, self-pairs are omitted.
\end{definition}
\vspace{-5mm}

The two quantities $C_\theta(\tau)$ and $D_{\mathrm{AG},\theta}(\tau_i,\tau_j)$ therefore describe complementary aspects of the adaptation geometry. The former characterizes the interaction between PDE- and constraint-induced components within a task, whereas the latter compares the complete quadratic adaptation landscapes of two tasks through both their curvature matrices and adapted optima. 
For a multi-regime task distribution, large between-regime divergence relative to within-regime divergence indicates that tasks from different regimes induce substantially different adaptation requirements under the learned representation. We therefore use $\bar D_{\mathrm{AG},\theta}$ as a diagnostic of cross-regime adaptation mismatch rather than as a direct predictor of prediction error.

Together, these results characterize two complementary aspects of task-specific adaptation geometry. The within-task PDE--C compatibility \(C_\theta(\tau)\) describes the interaction between the PDE- and constraint-induced components of the least-squares solution. 
In contrast, the adaptation-geometry divergence \(D_{\mathrm{AG},\theta}(\tau_i,\tau_j)\) compares two complete task-specific adaptation landscapes through both their curvature matrices \(G_i,G_j\) and their adapted optima \(w_i^\star,w_j^\star\). Consequently, the mean divergence \(\bar D_{\mathrm{AG},\theta}(\mathcal T,\mathcal S)\) provides a representation-dependent diagnostic of mismatch between task sets. A substantially larger between-regime divergence than within-regime divergence indicates that different regimes induce distinct adaptation requirements under the same learned representation.
Under heterogeneous multi-regime task distributions, a single task-independent representation must accommodate solution structures arising from all regimes. As demonstrated empirically in Section~\ref{subsec:helmholtz_toy}, such heterogeneity can lead to representational compromise and negative transfer under joint training. This motivates a regime-adaptive representation that can retain shared structure while adapting continuously to task-dependent solution characteristics.

\vspace{-1mm}
\subsection{Regime-adaptive meta-learning}
\label{subsec:task_aware_meta}
\vspace{-1mm}

To avoid explicit regime assignment, we introduce a \emph{regime-adaptive} meta-learning model that conditions the representation on task information, enabling a single model to express regime-dependent behaviors without expert selection~\citep{perez2018film, ha2017hypernetworks}.
Our Regime-Adaptive Meta-Learning network (RAML) consists of three components:
(i) a coordinate feature extractor $\phi_\sigma(\mathbf{x})\in\mathbb{R}^{H_x}$, where $\mathbf{x}:=(x,t)$
(ii) a task encoder $\eta_\psi(\tau)\in\mathbb{R}^{H_\tau}$, and
(iii) a fusion network $q_\xi(\cdot)$ that produces a fused feature vector $f\in\mathbb{R}^{H}$.
Concretely, $z(\mathbf{x}) = \phi_\sigma(\mathbf{x})$ is the coordinate feature, $e(\tau) = \eta_\psi(\tau)$ is the task embedding, and $f(\mathbf{x},\tau)=q_\xi\!\big(z(\mathbf{x}),e(\tau)\big)$ is the fused feature.
The prediction is given by a linear head on the fused feature:
$
u_{\Theta}(\mathbf{x};\tau) = f_\Theta(\mathbf{x},\tau)^\top w^\star(\tau;\Theta),
$
where $w^\star(\tau;\Theta) \in\mathbb{R}^{H}$ is just-in-time adapted per task by a physics-informed least-squares solver based on Eq.~\eqref{eq:w_opt}, and $\Theta=(\sigma,\psi,\xi)$. Thus, task information affects not only the representation $f_\Theta(\mathbf{x},\tau)$ but also the task-specific least-squares adaptation system constructed from this representation and hence $G(\tau;\Theta)$ and $w^\star(\tau;\Theta)$. 
The RAML objective can be written as

\begin{equation}
    \mathcal{L}_{\mathrm{RAML}}(\Theta)
    = \mathcal{L} \!\left( f_\Theta(\mathbf{x},\tau)^\top w^\star(\tau;\Theta), \,y \right),
\end{equation}
where \(y\) denotes the outer-loop target used for meta-training. This formulation can be viewed as an assignment-free alternative to feature-level MoE.
For readability, we suppress the explicit dependence on $\Theta$ below when it is clear from context.
Let $\Sigma_K := \{x\in \mathbb{R}^K_+: x^\top \mathbf{1}_K=1\}$ denote the $K$-dimensional simplex.
A feature-level MoE combines expert features $f_k(\mathbf{x})$ using a gating vector $a(\tau)\in\Sigma_K$:
\vspace{-2mm}
\begingroup 
\setlength{\abovedisplayskip}{0pt} 
\setlength{\belowdisplayskip}{3pt} 
\setlength{\abovedisplayshortskip}{0pt} 
\setlength{\belowdisplayshortskip}{3pt}

\begin{equation}
    \mathcal{L}\big(\sum_{k=1}^{K} a_k(\tau)\, f_k(\mathbf{x})^\top w^\star(\tau), \; y\big).
\end{equation}
\endgroup
\par\noindent
With Top-1 routing, this reduces to selecting a single expert feature $f_{k^\star}(\mathbf{x})$, where $k^\star=\arg\max_k a_k(\tau)$:
\begin{equation}
\mathcal{L}\big(f_{k^\star}(\mathbf{x})^\top w^\star(\tau), y\big).
\end{equation}
Although MoE can express regime specialization, it depends on jointly learning experts and a routing function. This can be brittle when regime boundaries are ambiguous or when some experts receive too few samples, leading to under-trained experts or routing collapse~\citep{shazeer2017outrageously, fedus2022switch, zhou2022mixture, lepikhin2020gshard, jacobs1991adaptive, jordan1994hierarchical, xu1994alternative}.
In contrast, RAML utilizes end-to-end learning without discrete expert assignment or auxiliary routing objectives and injects task information directly through $e(\tau)$ and the fusion mapping $q_\xi$.
Therefore, regime awareness emerges implicitly from the task embedding $e(\tau)$, allowing the model to separate tasks in the embedding space without explicit regime labels, task and regime partitioning, or a pre-specified number of regimes.
Unlike MoE, which typically forms a gating-weighted linear combination of expert features or predictions, 
RAML constructs the task-conditioned feature $f_\Theta(\mathbf{x},\tau)$ directly through a nonlinear fusion of coordinate and task information, allowing the model to capture complex and higher-order relationships.

RAML is also conceptually distinct from standard task conditioning, FiLM modulation~\citep{perez2018film}, and hypernetwork-based parameter generation~\citep{ha2017hypernetworks}. Standard concatenation-based conditioning and FiLM condition a representation through task-dependent inputs or modulation, while Hypernetworks generate task-dependent model parameters directly from the task descriptor. In contrast, RAML combines task-conditioned representation learning with explicit just-in-time adaptation: $w^\star(\tau)$ is obtained from a task-specific physics-constrained least-squares system whose geometry depends jointly on the PDE operator and the task-conditioned representation.

In practice, the explicit PDE task descriptor $\tau$ may not always be available.
In such cases, the task encoder $\eta_\psi(\tau)$ can be replaced by a task inference network that estimates the embedding from context observations, e.g., boundary samples~\citep{pmlr-v80-garnelo18a, garnelo2018neural, kim2018attentive}.
This yields a regime-adaptive model that remains applicable even when task parameters are partially observed or implicit; this issue is further investigated in Section~\ref{subsec:ab}.

\begin{table*}[t]
\centering
\caption{Two-regime Helmholtz experiment over five runs. Values denote the mean $\pm$ standard deviation across five training seeds after averaging over the 16 unseen tasks in each test regime. $\bar D_{\mathrm{AG},\theta}(\mathcal T,\mathcal S)$ denotes the mean adaptation-geometry divergence between the training-task set $\mathcal T$ and the unseen test-task set $\mathcal S$ under the same learned representation.}
\label{tab:helmholtz_two_regime_seen_unseen}
\renewcommand{\arraystretch}{1.15}
\setlength{\tabcolsep}{8pt}
\resizebox{0.88\linewidth}{!}{
\begin{tabular}{llccc}
\toprule
\textbf{Train} & \textbf{Test}
& \textbf{MAE} $\downarrow$
& \textbf{MSE} $\downarrow$
& \textbf{$\bar D_{\mathrm{AG},\theta}(\mathcal T,\mathcal S)$} \\
\midrule
\multirow{2}{*}{Group A}
& Group A
& $1.34{\times}10^{-1}\pm1.43{\times}10^{-1}$
& $4.54{\times}10^{-2}\pm5.99{\times}10^{-2}$
& $8.96{\times}10^{3}\pm3.92{\times}10^{3}$ \\
& Group B
& $3.31{\times}10^{-1}\pm7.53{\times}10^{-2}$
& $1.68{\times}10^{-1}\pm7.18{\times}10^{-2}$
& $7.91{\times}10^{7}\pm7.36{\times}10^{7}$ \\
\midrule
\multirow{2}{*}{Group B}
& Group B
& $1.04{\times}10^{-2}\pm9.00{\times}10^{-3}$
& $3.35{\times}10^{-4}\pm3.36{\times}10^{-4}$
& $2.98{\times}10^{6}\pm4.12{\times}10^{5}$ \\
& Group A
& $3.80{\times}10^{-1}\pm8.32{\times}10^{-4}$
& $2.31{\times}10^{-1}\pm3.89{\times}10^{-4}$
& $2.50{\times}10^{8}\pm1.17{\times}10^{6}$ \\
\midrule
\multirow{2}{*}{Group A+B}
& Group A
& $3.55{\times}10^{-1}\pm3.90{\times}10^{-2}$
& $1.97{\times}10^{-1}\pm5.15{\times}10^{-2}$
& $4.48{\times}10^{9}\pm9.87{\times}10^{9}$ \\
& Group B
& $2.85{\times}10^{-1}\pm1.54{\times}10^{-1}$
& $1.43{\times}10^{-1}\pm9.79{\times}10^{-2}$
& $4.63{\times}10^{9}\pm1.02{\times}10^{10}$ \\
\bottomrule
\end{tabular}
}
\vspace{-4mm}
\end{table*}

\begin{table*}[!t]
\centering
\scriptsize
\renewcommand{\arraystretch}{1.08}
\setlength{\tabcolsep}{5pt}

\caption{MSE comparisons on the Helmholtz equation, two-compartment pharmacokinetic (PK) ODE system, and convection equation.
Results are reported as mean $\pm$ standard deviation over five runs.}
\label{tab:all_results_mse}

\resizebox{0.98\linewidth}{!}{
\begin{tabular}{@{}llccc@{}}
\toprule
Problem & Method & Group A MSE$\downarrow$ & Group B MSE$\downarrow$ & Overall MSE$\downarrow$ \\
\midrule

\multirow{18}{*}{Helmholtz}
& MMoE & $2.425\times10^{-3}\pm3.27\times10^{-4}$ & $2.391\times10^{-1}\pm2.82\times10^{-5}$ & $1.208\times10^{-1}\pm1.69\times10^{-4}$ \\
& PLE-regime & $1.131\times10^{-3}\pm2.01\times10^{-4}$ & $2.050\times10^{-3}\pm2.02\times10^{-4}$ & $1.590\times10^{-3}\pm5.16\times10^{-5}$ \\
& Soft MoE & $1.306\times10^{-3}\pm7.23\times10^{-4}$ & $1.661\times10^{-3}\pm2.62\times10^{-4}$ & $1.483\times10^{-3}\pm4.12\times10^{-4}$ \\
\cmidrule(lr){2-5}
& MMoE + JITA & $3.538\times10^{-4}\pm1.78\times10^{-4}$ & $2.563\times10^{-1}\pm3.47\times10^{-3}$ & $1.283\times10^{-1}\pm1.78\times10^{-3}$ \\
& PLE-regime + JITA & $4.595\times10^{-4}\pm3.56\times10^{-4}$ & $2.446\times10^{-1}\pm2.18\times10^{-3}$ & $1.225\times10^{-1}\pm1.24\times10^{-3}$ \\
& Soft MoE + JITA & $7.095\times10^{-4}\pm4.64\times10^{-4}$ & $1.880\times10^{-3}\pm4.84\times10^{-4}$ & $1.295\times10^{-3}\pm2.62\times10^{-4}$ \\
\cmidrule(lr){2-5}
& P2INN & $1.497\times10^{1}\pm1.11\times10^{1}$ & $3.440\times10^{1}\pm1.54\times10^{1}$ & $2.468\times10^{1}\pm9.67\times10^{0}$ \\
& FiLM & $5.012\times10^{-3}\pm8.24\times10^{-4}$ & $4.215\times10^{-1}\pm3.11\times10^{-1}$ & $2.133\times10^{-1}\pm1.55\times10^{-1}$ \\
& HyperPINN & $1.258\times10^{-2}\pm4.11\times10^{-3}$ & $4.583\times10^{-2}\pm3.23\times10^{-2}$ & $2.921\times10^{-2}\pm1.77\times10^{-2}$ \\
& P2INN + JITA & $1.339\times10^{-2}\pm7.63\times10^{-3}$ & $2.198\times10^{-1}\pm1.75\times10^{-2}$ & $1.166\times10^{-1}\pm1.10\times10^{-2}$ \\
& FiLM + JITA & $3.561\times10^{-4}\pm5.57\times10^{-5}$ & $2.389\times10^{-1}\pm5.99\times10^{-5}$ & $1.196\times10^{-1}\pm3.06\times10^{-5}$ \\
& HyperPINN + JITA & \bm{$1.133\times10^{-4}\pm2.72\times10^{-5}$} & $2.387\times10^{-1}\pm1.16\times10^{-4}$ & $1.194\times10^{-1}\pm6.66\times10^{-5}$ \\
\cmidrule(lr){2-5}
& DeepONet & $4.423\times10^{-2}\pm4.85\times10^{-3}$ & $2.396\times10^{-1}\pm2.71\times10^{-4}$ & $1.419\times10^{-1}\pm2.46\times10^{-3}$ \\
& FNO & $2.775\times10^{-2}\pm1.57\times10^{-2}$ & $3.927\times10^{-2}\pm2.05\times10^{-2}$ & $3.351\times10^{-2}\pm1.39\times10^{-2}$ \\
& PINO & $5.140\times10^{-1}\pm3.20\times10^{-1}$ & $1.601\times10^{-1}\pm8.01\times10^{-2}$ & $3.371\times10^{-1}\pm1.60\times10^{-1}$ \\
\cmidrule(lr){2-5}
& MMAML & $5.443\times10^{-2}\pm2.37\times10^{-2}$ & $2.395\times10^{-1}\pm1.89\times10^{-2}$ & $1.470\times10^{-1}\pm1.21\times10^{-2}$ \\
\cmidrule(lr){2-5}
& Oracle-routing MoE & $4.544\times10^{-2}\pm5.99\times10^{-2}$ & \bm{$3.349\times10^{-4}\pm3.36\times10^{-4}$} & $2.289\times10^{-2}\pm2.99\times10^{-2}$ \\
\cmidrule(lr){2-5}
& RAML (ours) 
& $1.064\times10^{-3}\pm2.35\times10^{-3}$ & $6.675\times10^{-4}\pm1.44\times10^{-3}$ & \bm{$8.658\times10^{-4}\pm1.90\times10^{-3}$} \\
\midrule

\multirow{18}{*}{PK ODE}
& MMoE & $7.431\times10^{0}\pm2.57\times10^{0}$ & $2.000\times10^{2}\pm2.08\times10^{2}$ & $1.037\times10^{2}\pm1.03\times10^{2}$ \\
& PLE-regime & $2.649\times10^{1}\pm1.10\times10^{1}$ & $8.040\times10^{1}\pm8.76\times10^{1}$ & $5.344\times10^{1}\pm4.64\times10^{1}$ \\
& Soft MoE & $9.638\times10^{0}\pm1.57\times10^{0}$ & $2.625\times10^{1}\pm2.11\times10^{0}$ & $1.794\times10^{1}\pm1.34\times10^{0}$ \\
\cmidrule(lr){2-5}
& MMoE + JITA & $5.221\times10^{-4}\pm1.57\times10^{-4}$ & $2.812\times10^{-2}\pm1.56\times10^{-2}$ & $1.432\times10^{-2}\pm7.76\times10^{-3}$ \\
& PLE-regime + JITA & $3.181\times10^{-5}\pm7.57\times10^{-6}$ & $8.691\times10^{-2}\pm3.99\times10^{-2}$ & $4.347\times10^{-2}\pm2.00\times10^{-2}$ \\
& Soft MoE + JITA & $1.815\times10^{-3}\pm3.68\times10^{-3}$ & $4.054\times10^{-1}\pm5.25\times10^{-1}$ & $2.036\times10^{-1}\pm2.64\times10^{-1}$ \\
\cmidrule(lr){2-5}
& P2INN & $5.589\times10^{1}\pm1.22\times10^{1}$ & $3.972\times10^{1}\pm3.28\times10^{0}$ & $4.781\times10^{1}\pm7.40\times10^{0}$ \\
& FiLM & $5.405\times10^{1}\pm1.83\times10^{1}$ & $3.001\times10^{2}\pm2.21\times10^{2}$ & $1.771\times10^{2}\pm1.10\times10^{2}$ \\
& HyperPINN & $3.242\times10^{1}\pm1.85\times10^{-1}$ & $4.381\times10^{1}\pm2.09\times10^{0}$ & $3.812\times10^{1}\pm1.04\times10^{0}$ \\
& P2INN + JITA & $1.501\times10^{-3}\pm1.19\times10^{-3}$ & $4.219\times10^{-2}\pm3.70\times10^{-2}$ & $2.185\times10^{-2}\pm1.87\times10^{-2}$ \\
& FiLM + JITA & $1.436\times10^{-5}\pm2.26\times10^{-5}$ & $2.418\times10^{0}\pm2.89\times10^{0}$ & $1.209\times10^{0}\pm1.44\times10^{0}$ \\
& HyperPINN + JITA & $2.620\times10^{-5}\pm6.60\times10^{-6}$ & $7.935\times10^{-2}\pm2.77\times10^{-2}$ & $3.969\times10^{-2}\pm1.39\times10^{-2}$ \\
\cmidrule(lr){2-5}
& DeepONet & $2.780\times10^{1}\pm4.11\times10^{0}$ & $1.079\times10^{2}\pm3.84\times10^{1}$ & $6.785\times10^{1}\pm1.96\times10^{1}$ \\
& FNO & $4.220\times10^{1}\pm1.61\times10^{1}$ & $2.685\times10^{2}\pm1.51\times10^{2}$ & $1.553\times10^{2}\pm7.77\times10^{1}$ \\
& PINO & $8.295\times10^{1}\pm1.56\times10^{1}$ & $1.118\times10^{2}\pm5.67\times10^{1}$ & $9.736\times10^{1}\pm3.47\times10^{1}$ \\
\cmidrule(lr){2-5}
& MMAML & $1.428\times10^{2}\pm6.88\times10^{0}$ & $1.187\times10^{2}\pm5.83\times10^{1}$ & $1.307\times10^{2}\pm2.64\times10^{1}$ \\
\cmidrule(lr){2-5}
& Oracle-routing MoE 
& $2.365\times10^{-4}\pm4.12\times10^{-5}$
& $3.914\times10^{-2}\pm5.84\times10^{-2}$
& $1.969\times10^{-2}\pm2.92\times10^{-2}$ \\
\cmidrule(lr){2-5}
& RAML (ours) & \bm{$6.828\times10^{-7}\pm2.53\times10^{-7}$} & \bm{$8.336\times10^{-3}\pm6.42\times10^{-3}$} & \bm{$4.168\times10^{-3}\pm3.21\times10^{-3}$} \\
\midrule

\multirow{18}{*}{Convection}
& MMoE & $7.999\times10^{-2}\pm1.98\times10^{-3}$ & $3.958\times10^{-1}\pm1.06\times10^{-1}$ & $2.379\times10^{-1}\pm5.33\times10^{-2}$ \\
& PLE-regime & $2.688\times10^{-2}\pm1.49\times10^{-2}$ & $9.013\times10^{-2}\pm3.98\times10^{-3}$ & $5.851\times10^{-2}\pm6.56\times10^{-3}$ \\
& Soft MoE & $1.949\times10^{-2}\pm2.90\times10^{-3}$ & $4.445\times10^{-3}\pm6.35\times10^{-4}$ & $1.197\times10^{-2}\pm1.55\times10^{-3}$ \\
\cmidrule(lr){2-5}
& MMoE + JITA & $5.056\times10^{-3}\pm4.65\times10^{-4}$ & $3.612\times10^{-1}\pm3.54\times10^{-2}$ & $1.831\times10^{-1}\pm1.76\times10^{-2}$ \\
& PLE-regime + JITA & $4.606\times10^{-3}\pm4.69\times10^{-4}$ & $2.890\times10^{-4}\pm1.55\times10^{-4}$ & $2.448\times10^{-3}\pm2.97\times10^{-4}$ \\
& Soft MoE + JITA & $8.049\times10^{-3}\pm1.85\times10^{-3}$ & $5.394\times10^{-4}\pm1.56\times10^{-4}$ & $4.294\times10^{-3}\pm9.58\times10^{-4}$ \\
\cmidrule(lr){2-5}
& P2INN & $7.239\times10^{-2}\pm8.07\times10^{-3}$ & $1.342\times10^{-1}\pm5.99\times10^{-2}$ & $1.033\times10^{-1}\pm2.77\times10^{-2}$ \\
& FiLM & $4.145\times10^{-2}\pm7.14\times10^{-3}$ & $7.965\times10^{-2}\pm5.17\times10^{-3}$ & $6.055\times10^{-2}\pm5.67\times10^{-3}$ \\
& HyperPINN & $8.573\times10^{-2}\pm1.62\times10^{-3}$ & $2.628\times10^{-1}\pm1.07\times10^{-1}$ & $1.743\times10^{-1}\pm5.37\times10^{-2}$ \\
& P2INN + JITA & $2.225\times10^{-3}\pm7.34\times10^{-4}$ & $2.350\times10^{-4}\pm1.03\times10^{-4}$ & $1.230\times10^{-3}\pm4.10\times10^{-4}$ \\
& FiLM + JITA & \bm{$2.202\times10^{-4}\pm8.69\times10^{-5}$} & \bm{$4.158\times10^{-7}\pm1.81\times10^{-7}$} & \bm{$1.103\times10^{-4}\pm4.34\times10^{-5}$} \\
& HyperPINN + JITA & $4.089\times10^{-2}\pm6.83\times10^{-3}$ & $2.018\times10^{-4}\pm4.12\times10^{-5}$ & $2.055\times10^{-2}\pm3.40\times10^{-3}$ \\
\cmidrule(lr){2-5}
& DeepONet & $8.668\times10^{-2}\pm9.52\times10^{-4}$ & $5.037\times10^{-1}\pm1.73\times10^{-2}$ & $2.952\times10^{-1}\pm8.70\times10^{-3}$ \\
& FNO & $7.236\times10^{-2}\pm8.51\times10^{-3}$ & $2.101\times10^{-1}\pm4.22\times10^{-2}$ & $1.412\times10^{-1}\pm2.40\times10^{-2}$ \\
& PINO & $8.927\times10^{-2}\pm2.67\times10^{-3}$ & $4.617\times10^{-1}\pm5.11\times10^{-2}$ & $2.755\times10^{-1}\pm2.46\times10^{-2}$ \\
\cmidrule(lr){2-5}
& MMAML & $5.799\times10^{-2}\pm2.63\times10^{-2}$ & $9.697\times10^{-3}\pm5.84\times10^{-3}$ & $3.384\times10^{-2}\pm1.24\times10^{-2}$ \\
\cmidrule(lr){2-5}
& Oracle-routing MoE 
& $4.691\times10^{-2}\pm7.46\times10^{-3}$
& $4.216\times10^{-1}\pm4.63\times10^{-3}$
& $2.343\times10^{-1}\pm5.58\times10^{-3}$ \\
\cmidrule(lr){2-5}
& RAML (ours) & $2.215\times10^{-2}\pm7.91\times10^{-3}$ & $2.709\times10^{-4}\pm7.46\times10^{-5}$ & $1.121\times10^{-2}\pm3.93\times10^{-3}$ \\
\bottomrule
\end{tabular}
}
\vspace{-3mm}
\end{table*}

\vspace{-1mm}
\section{Experiments}
\vspace{-1mm}

In this section, we investigate the cross-regime negative transfer and verify the effectiveness of our proposed method RAML on four multi-regime PDE benchmarks. Besides, we present the ablation studies of RAML on the regime separation ability, the task encoder inputs, and the feature dimension.

\vspace{-1mm}
\subsection{Experimental setting}
\label{subsec:exp_setting}
\vspace{-1mm}

\textbf{Multi-regime parameterization.}
Unless otherwise specified, for each benchmark, we construct a two-regime task distribution $p(\tau)=\sum_{g=1}^{G=2}\pi_g p_g(\tau)$, where each regime corresponds to a distinct range of parameters. Each task in the regime is defined by a task descriptor $\tau$ that specifies the parameters of the underlying ODE/PDE, together with a set of collocation points and constraint points.
We adopt a task-level split to evaluate generalization:
training tasks are sampled from the training portion of each regime, while test tasks are disjoint tasks sampled from held-out parameter values.
We consider two test settings:
(i) in-regime generalization, where test tasks come from the same regimes as training but with unseen parameter values, and
(ii) cross-regime generalization, where test tasks are sampled from regimes not observed during training.

\noindent
\textbf{Baselines.}
We compare with several baselines:
(1) learned-routing mixture-of-experts baselines, including MMoE~\citep{ma2018modeling}, PLE~\citep{tang2020progressive}, and Soft MoE~\citep{puigcerversparse} with their JITA-augmented variants; (2) task-conditioned methods P2INN~\citep{cho2024parameterized}, FiLM~\citep{perez2018film}, and HyperPINN~\citep{de2021hyperpinn} with their JITA-augmented variants; 
(4) multimodal learning methods MMAML~\citep{vuorio2019multimodal};
(5) operator-learning methods DeepONet~\citep{lu2019deeponet}, FNO~\citep{li2020fourier}, and PINO~\citep{li2024physics}; and 
(6) a mixture-of-experts (MoE) meta-learner with perfect regime partitioning, i.e., an oracle-routing MoE.

\noindent
\textbf{Implementation.}
MLP is chosen as backbone, implemented in JAX, trained in double precision, and is optimized by the Adam optimizer~~\citep{KDP14}. We use a one-layer MLP coordinate encoder $\phi_\sigma(\mathbf{x})$, a two-layer MLP task encoder $\eta_\psi(\tau)$, and a two-layer MLP fusion network $q_\xi(\cdot)$. The number of training epochs is 3000, the mini-batch of tasks is 4, the batch size in each task is full batch, and the learning rate is $1\times10^{-3}$. $\lambda$ and $\mu$ are learned during training. All results are obtained by five runs.

\noindent
\textbf{Evaluation metrics.}
We evaluate performance using mean-squared error (MSE) and mean absolute error (MAE).

\vspace{-1mm}
\subsection{Helmholtz equation}
\label{subsec:helmholtz_toy}
\vspace{-1mm}

To investigate cross-regime negative transfer and PDE--C compatibility, we consider the parameterized Helmholtz equation on a bounded domain $\Omega\subset\mathbb{R}^2$,
\vspace{-3mm}
{
\setlength{\abovedisplayskip}{0pt}
\setlength{\belowdisplayskip}{3pt}
\setlength{\abovedisplayshortskip}{0pt}
\setlength{\belowdisplayshortskip}{3pt}

\begin{equation}
u_{xx} + u_{yy} + k^2 u = g(x,y;\tau), \nonumber
\label{eq:helmholtz_exp_pde}
\end{equation}
}
\par\noindent
with Dirichlet boundary condition $u(\mathbf{x};\tau)=u_b(\mathbf{x};\tau)$ on $\partial\Omega$.
We generate tasks $\tau := (a_1,a_2,k)$ by defining 
$g(x,y;\tau) = \big(k^2-(a_1\pi)^2-(a_2\pi)^2\big)\sin(a_1\pi x)\,\sin(a_2\pi y)$,
which yields the analytical solution
$u(x,y;\tau) = \sin(a_1\pi x)\,\sin(a_2\pi y)$. 
We construct a two-regime task distribution by sampling $\tau$ from two parameter regions:
\vspace{-3mm}
\begin{align}
\text{Group A:}\quad & k = 1,\quad a_1,a_2 \sim \mathcal{U}(2,2.1), \nonumber
\\
\text{Group B:}\quad & k = 5,\quad a_1,a_2 \sim \mathcal{U}(6,6.1). \nonumber
\end{align}

\vspace{-3mm}
To examine cross-regime generalization and negative transfer, we train meta-learners on Group~A, Group~B, and Group~A+B, and evaluate them on unseen tasks from both regimes. Table~\ref{tab:helmholtz_two_regime_seen_unseen} reports that: 
(i) cross-regime transfer causes negative transfer and leads to substantial performance degradation, with MSE increasing by $3.70\times$ for Model~A and $690.47\times$ for Model~B; 
(ii) joint training also induces negative transfer and representation compromise, increasing the Group~A and Group~B MSEs by $4.34\times$ and $428.05\times$, respectively;
(iii) these changes are accompanied by increased mean adaptation-geometry divergence $\bar D_{\mathrm{AG},\theta}(\mathcal T,\mathcal S)$. 
For Model~A, $\bar D_{\mathrm{AG},\theta}(\mathcal T,\mathcal S)$ increases from $8.96\times10^{3}$ for Group~A test tasks to $7.91\times10^{7}$ for Group~B test tasks, while for Model~B it increases from $2.98\times10^{6}$ to $2.50\times10^{8}$ when moving from same-regime to cross-regime evaluation.
These results indicate that tasks from different Helmholtz regimes induce substantially different task-specific adaptation landscapes under a fixed learned representation. The large cross-regime divergence therefore provides a geometry-aware diagnostic of regime mismatch, complementing the observed degradation in prediction accuracy. For the jointly trained model, the increased errors on both regimes are consistent with a representational compromise caused by sharing a single task-independent representation across heterogeneous task distributions. Importantly, $\bar D_{\mathrm{AG},\theta}$ is used to characterize adaptation mismatch rather than as a direct predictor of prediction error, and its absolute values should be compared only within the same learned representation.

Table~\ref{tab:all_results_mse} compares the performance of RAML and the baselines on the Helmholtz equation. 
RAML achieves the best generalization and even outperforms the MoE oracle, thereby mitigating negative transfer and narrowing the gap to the oracle upper bound.
Overall, these results support our claim that multi-regime PDE families require regime-adaptive adaptation beyond a single global meta-solution, and that RAML provides an effective mechanism for improving generalization across regimes.

\vspace{-1mm}
\subsection{Two-compartment pharmacokinetic (PK) ODE system}
\vspace{-1mm}

We next consider a two-compartment pharmacokinetic (PK) ODE system with absorption $K_a\in\mathbb{R}_+^*$ and elimination $K_e\in\mathbb{R}_+^*$, shifted by an absorption lag time $t_{\mathrm{lag}}\in\mathbb{R}_+$.
Let $A_1(t)$ and $A_2(t)$ denote the drug amount in the absorption compartment and the peripheral compartment. The lagged dynamics can be written as
\vspace{-1mm}
{
\setlength{\abovedisplayskip}{0pt}
\setlength{\belowdisplayskip}{3pt}
\setlength{\abovedisplayshortskip}{0pt}
\setlength{\belowdisplayshortskip}{3pt}

\begin{equation}
\label{eq:pk_two_compartment_tlag}
\begin{aligned}
&A_1(t)=0,\;A_2(t)=0 \quad &\text{for } t<t_{\mathrm{lag}},\\
&\frac{\mathrm d A_1(t)}{\mathrm d t} = -K_a A_1(t),\\
&\frac{\mathrm d A_2(t)}{\mathrm d t} = K_a A_1(t) - K_e A_2(t),
\quad &\text{for } t\ge t_{\mathrm{lag}}. \nonumber
\end{aligned}
\end{equation}
}

We sample task parameters
$\tau=(K_a,K_e,t_{\mathrm{lag}})$ from two parameter regions:
Group A uses $K_a\sim\mathcal{U}(5.0,6.0)$, $K_e\sim\mathcal{U}(0.1,0.5)$, and
$t_{\mathrm{lag}}=0$, while Group B uses $K_a\sim\mathcal{U}(0.2,0.5)$,
$K_e\sim\mathcal{U}(10.0,15.0)$, and $t_{\mathrm{lag}}=2.0$.
For evaluation, Group A uses
$K_a\sim\mathcal{U}(5.0,6.0)$, $K_e\sim\mathcal{U}(0.1,0.5)$, and
$t_{\mathrm{lag}}=0$, whereas Group B uses $K_a\sim\mathcal{U}(0.2,0.5)$,
$K_e\sim\mathcal{U}(10.0,15.0)$, and $t_{\mathrm{lag}}=3.0$.

According to Table~\ref{tab:all_results_mse}, RAML consistently performs significantly better than all the other baselines across all regimes, even the MoE Oracle experts, proving its effectiveness. 
The effectiveness of RAML may be attributed to the ability of RAML to separate the regimes according to the task information, which is especially important for this lag-time ODE system where the solutions exhibit a clear two-phase behavior. RAML can use the task embedding to separate the regimes across different lag times.

\vspace{-1mm}
\subsection{Convection equation}
\vspace{-1mm}

We consider the convection equation:
\vspace{-3mm}
{
\setlength{\abovedisplayskip}{0pt}
\setlength{\belowdisplayskip}{3pt}
\setlength{\abovedisplayshortskip}{0pt}
\setlength{\belowdisplayshortskip}{3pt}

\begin{equation}
\label{eq:convection_def}
\partial_t u(\mathbf{x},t;\tau) + \mathbf{v}(\tau)\cdot \nabla u(\mathbf{x},t;\tau) = 0,
\quad (\mathbf{x},t)\in \Omega\times[0,T],
\end{equation}
}
where $\nabla$ denotes the spatial gradient, $\mathbf{v}(\tau)\in\mathbb{R}^d$ is the advection velocity.
For the convection benchmark, we consider two regimes: Group A with $\mathbf{v}\sim\mathcal{U}(-25.0,-5.0)$ and $u(x,0)=1+\sin(0.5x)$, and Group B with $\mathbf{v}\sim\mathcal{U}(1.0,1.5)$ and $u(x,0)=1+0.5\sin(3x)+\cos(5x)$.
As shown in Table~\ref{tab:all_results_mse}, RAML substantially improves over the non-JITA baselines on Group~B and remains competitive on Group~A, where its MSE is slightly higher than that of Soft MoE. However, the JITA-augmented baselines reveal that the physics-constrained adaptation mechanism itself is particularly effective for this benchmark. In particular, P2INN+JITA, PLE+JITA, and FiLM+JITA achieve lower overall MSE than RAML, with FiLM+JITA providing the strongest performance. These results indicate that the benefit of RAML is not uniform across all PDE families: for the convection problem, a simpler task-conditioning mechanism combined with JITA can be sufficient, whereas the additional flexibility of RAML does not translate into further accuracy gains. Nevertheless, RAML remains substantially more accurate than the corresponding non-JITA task-conditioned and operator-learning baselines, especially on Group~B.

\begin{table*}[t]
\centering
\caption{Comparisons on 3-regime 6D parametric diffusion-reaction equation.}
\label{tab:6d_3regimes}
\small
\setlength{\tabcolsep}{5pt}
\resizebox{0.99\linewidth}{!}{
\begin{tabular}{lcccc}
\toprule
Method
& Regime A MSE
& Regime B MSE
& Regime C MSE
& Overall MSE \\
\midrule
MMoE
& $4.548\times10^{-3} \pm 2.28\times10^{-3}$
& $6.181\times10^{-3} \pm 1.81\times10^{-3}$
& $2.345\times10^{-2} \pm 5.76\times10^{-3}$
& $1.139\times10^{-2} \pm 2.10\times10^{-3}$ \\
PLE-regime
& $8.873\times10^{-3} \pm 2.32\times10^{-3}$
& $2.579\times10^{-3} \pm 2.63\times10^{-4}$
& $5.588\times10^{-3} \pm 1.56\times10^{-3}$
& $5.680\times10^{-3} \pm 9.06\times10^{-4}$ \\
SoftMoE
& $5.222\times10^{-3} \pm 1.71\times10^{-3}$
& $4.766\times10^{-3} \pm 1.04\times10^{-3}$
& $3.902\times10^{-3} \pm 1.46\times10^{-3}$
& $4.630\times10^{-3} \pm 8.84\times10^{-4}$ \\
\midrule
MMoE+JITA
& $1.613\times10^{-5} \pm 6.03\times10^{-6}$
& $1.523\times10^{-2} \pm 9.52\times10^{-3}$
& $1.277\times10^{0} \pm 9.52\times10^{-1}$
& $4.307\times10^{-1} \pm 3.19\times10^{-1}$ \\
PLE+JITA
& $1.491\times10^{-3} \pm 1.91\times10^{-3}$
& $2.059\times10^{-1} \pm 9.91\times10^{-2}$
& $8.978\times10^{-1} \pm 8.28\times10^{-1}$
& $3.684\times10^{-1} \pm 3.05\times10^{-1}$ \\
SoftMoE+JITA
& $3.187\times10^{-4} \pm 7.77\times10^{-5}$
& $8.546\times10^{-3} \pm 1.10\times10^{-2}$
& $3.916\times10^{-3} \pm 1.68\times10^{-3}$
& $4.260\times10^{-3} \pm 3.88\times10^{-3}$ \\
\midrule
P2INN
& $3.768\times10^{-2} \pm 2.07\times10^{-2}$
& $2.641\times10^{-1} \pm 1.53\times10^{-1}$
& $3.391\times10^{-1} \pm 1.23\times10^{-1}$
& $2.136\times10^{-1} \pm 7.48\times10^{-2}$ \\
FiLM
& $3.841\times10^{-3} \pm 1.39\times10^{-3}$
& $1.617\times10^{-3} \pm 7.29\times10^{-4}$
& $2.250\times10^{-3} \pm 6.37\times10^{-4}$
& $2.569\times10^{-3} \pm 8.90\times10^{-4}$ \\
HyperPINN
& $4.760\times10^{-3} \pm 2.07\times10^{-3}$
& $7.424\times10^{-3} \pm 2.17\times10^{-3}$
& $8.710\times10^{-3} \pm 9.49\times10^{-4}$
& $6.965\times10^{-3} \pm 1.22\times10^{-3}$ \\
\midrule
P2INN+JITA
& $9.349\times10^{-2} \pm 8.19\times10^{-2}$
& $4.913\times10^{0} \pm 5.13\times10^{0}$
& $4.619\times10^{0} \pm 3.71\times10^{0}$
& $3.208\times10^{0} \pm 2.94\times10^{0}$ \\
FiLM+JITA
& $7.460\times10^{-6} \pm 2.62\times10^{-6}$
& $2.542\times10^{-3} \pm 5.79\times10^{-4}$
& $1.273\times10^{0} \pm 7.38\times10^{-1}$
& $4.252\times10^{-1} \pm 2.46\times10^{-1}$ \\
HyperPINN+JITA
& $2.176\times10^{-6} \pm 1.78\times10^{-6}$
& $2.493\times10^{-4} \pm 9.07\times10^{-5}$
& $1.417\times10^{-2} \pm 1.45\times10^{-2}$
& $4.807\times10^{-3} \pm 4.82\times10^{-3}$ \\
\midrule
DeepONet
& $1.136\times10^{-3} \pm 7.62\times10^{-4}$
& $4.038\times10^{-3} \pm 7.02\times10^{-4}$
& $5.551\times10^{-2} \pm 1.23\times10^{-2}$
& $2.023\times10^{-2} \pm 4.40\times10^{-3}$ \\
FNO
& $3.372\times10^{-2} \pm 8.28\times10^{-3}$
& $9.595\times10^{-2} \pm 3.63\times10^{-2}$
& $1.393\times10^{-1} \pm 6.21\times10^{-2}$
& $8.966\times10^{-2} \pm 3.42\times10^{-2}$ \\
PINO
& $5.244\times10^{-2} \pm 4.45\times10^{-3}$
& $1.646\times10^{-1} \pm 1.48\times10^{-2}$
& $8.473\times10^{-1} \pm 5.44\times10^{-1}$
& $3.548\times10^{-1} \pm 1.84\times10^{-1}$ \\
\midrule
MMAML
& $3.545\times10^{-3} \pm 9.41\times10^{-4}$
& $4.409\times10^{-3} \pm 9.57\times10^{-4}$
& $1.891\times10^{-2} \pm 5.97\times10^{-3}$
& $8.956\times10^{-3} \pm 1.79\times10^{-3}$ \\
\midrule
Oracle-routing MoE
& $2.562\times10^{-7} \pm 4.85\times10^{-8}$
& $1.871\times10^{-4} \pm 1.42\times10^{-5}$
& $4.076\times10^{-3} \pm 3.19\times10^{-4}$
& $1.421\times10^{-3} \pm 1.11\times10^{-4}$ \\
\midrule
RAML (ours)
& $\mathbf{1.695\times10^{-7} \pm 7.07\times10^{-8}}$
& $\mathbf{4.743\times10^{-6} \pm 1.44\times10^{-6}}$
& $\mathbf{8.314\times10^{-5} \pm 2.02\times10^{-5}}$
& $\mathbf{2.935\times10^{-5} \pm 7.21\times10^{-6}}$ \\
\bottomrule
\end{tabular}
}
\end{table*}

\vspace{-1mm}
\subsection{Three-regime 6D parametric diffusion-reaction equation}
\label{subsec:exp_dr6d}
\vspace{-1mm}

We consider a nonlinear diffusion-reaction equation:
\vspace{-3mm}
{
\setlength{\abovedisplayskip}{0pt}
\setlength{\belowdisplayskip}{3pt}
\setlength{\abovedisplayshortskip}{0pt}
\setlength{\belowdisplayshortskip}{3pt}

\begin{equation}
\label{eq:dr6d}
\Delta u(x,y;\tau) + u(1-u^2)=f,
\qquad (x,y)\in\Omega,
\end{equation}
}
\par\noindent
where each task is parameterized by the six-dimensional descriptor $\tau=(a_1,a_2,w_1,w_2,w_3,w_4)$ and $f(x,y;\tau) = u_{xx}(x,y;\tau)+u_{yy}(x,y;\tau)+u(x,y;\tau)\big(1-u(x,y;\tau)^2\big)$.
To construct a three-regime task distribution, we sample the amplitudes
$(a_1,a_2)$ and frequencies $(w_1,w_2,w_3,w_4)$ from three disjoint parameter boxes. 
\vspace{-3mm}
\begin{align}
\text{Group A:}\quad
& a_1,a_2 \sim \mathcal{U}([0.1, 0.4]), \ 
w_1,w_2,w_3,w_4 \sim \mathcal{U}([1.0, 2.33]), \nonumber\\
\text{Group B:}\quad
& a_1,a_2 \sim \mathcal{U}([0.4, 0.7]), \ 
w_1,w_2,w_3,w_4 \sim \mathcal{U}([2.33, 3.66]). \nonumber\\
\text{Group C:}\quad
& a_1,a_2 \sim \mathcal{U}([0.7, 1.0]), \ 
w_1,w_2,w_3,w_4 \sim \mathcal{U}([3.66, 5.0]). \nonumber
\end{align}

\vspace{-3mm}
According to Table~\ref{tab:6d_3regimes}, the 3-regime 6D diffusion-reaction benchmark exhibits increasingly oscillatory solution structures from Group~A to Group~C as the amplitude and frequency ranges increase. Most baselines show larger errors on Groups~B and C than on Group~A, indicating increased difficulty in representing the higher-frequency regimes within a single model.

Among the learned-routing baselines, MMoE, PLE, and Soft MoE perform reasonably in some cases but remain far behind RAML, especially on the more challenging high-frequency regimes. Adding JITA improves some results, such as Group~A, but the gains are inconsistent and can degrade performance on Group~B or Group~C. This indicates that test-time adaptation alone cannot fully resolve the representation mismatch caused by heterogeneous regime structures. Similarly, the parameter-conditioned baselines P2INN, FiLM, and HyperPINN remain sensitive to the regime shift. Although FiLM performs competitively among these baselines, it is still substantially worse than RAML. 

The standard task-conditioned baselines also exhibit sensitivity to the regime shift. FiLM performs best among P2INN, FiLM, and HyperPINN, with an overall MSE of $2.569\times10^{-3}$, but remains considerably less accurate than RAML. The operator-learning baselines show a similar degradation on the later regimes. DeepONet performs relatively well on Group~A but its MSE increases to $5.551\times10^{-2}$ on Group~C, while FNO and PINO exhibit larger errors across the three regimes. MMAML, which explicitly addresses multimodal task distributions through task-dependent modulation and gradient-based inner adaptation, improves over several standard baselines but still attains an MSE of $1.891\times10^{-2}$ on Group~C.

In contrast, RAML achieves the lowest MSE on all three groups, with an overall MSE of $2.935\times10^{-5}$. Its advantage is particularly pronounced on Groups~B and C, where it attains $4.743\times10^{-6}$ and $8.314\times10^{-5}$, respectively. On this benchmark, the results support the benefit of combining a continuous task-conditioned representation with physics-constrained just-in-time adaptation, allowing the representation to vary with the task descriptor while retaining an explicit task-specific physics-constrained adaptation step.

\begin{table*}[t]
\centering
\caption{Performance on the continuous Helmholtz benchmark with separated-end
training. Training tasks are drawn from the two ends of the continuous family,
while $\gamma\in[0.4,0.6]$ is entirely unseen during training.
Results are MSE mean $\pm$ standard deviation over five runs.}
\label{tab:helmholtz_continuous_separated}
\small
\setlength{\tabcolsep}{5pt}
\resizebox{0.99\linewidth}{!}{
\begin{tabular}{lcccc}
\toprule
Method
& Regime A MSE
& In-between Regime MSE
& Regime B MSE
& Overall MSE \\
\midrule
MMoE
& $1.650\times10^{-2} \pm 3.16\times10^{-3}$
& $6.457\times10^{-2} \pm 1.19\times10^{-3}$
& $1.691\times10^{-1} \pm 2.66\times10^{-4}$
& $8.609\times10^{-2} \pm 1.56\times10^{-3}$ \\
PLE
& $5.716\times10^{-3} \pm 4.49\times10^{-3}$
& $3.132\times10^{-2} \pm 2.72\times10^{-2}$
& $3.250\times10^{-2} \pm 3.53\times10^{-2}$
& $2.201\times10^{-2} \pm 2.10\times10^{-2}$ \\
SoftMoE
& $5.333\times10^{-5} \pm 1.77\times10^{-5}$
& $5.317\times10^{-3} \pm 2.62\times10^{-3}$
& $6.897\times10^{-5} \pm 2.55\times10^{-5}$
& $1.312\times10^{-3} \pm 6.36\times10^{-4}$ \\

\midrule
MMoE+JITA
& $1.092\times10^{-2} \pm 3.28\times10^{-5}$
& $6.223\times10^{-2} \pm 2.19\times10^{-4}$
& $1.688\times10^{-1} \pm 4.11\times10^{-4}$
& $8.327\times10^{-2} \pm 1.95\times10^{-4}$ \\
PLE+JITA
& $1.086\times10^{-2} \pm 6.25\times10^{-5}$
& $6.249\times10^{-2} \pm 1.18\times10^{-4}$
& $1.684\times10^{-1} \pm 6.27\times10^{-4}$
& $8.317\times10^{-2} \pm 2.61\times10^{-4}$ \\
SoftMoE+JITA
& $6.782\times10^{-5} \pm 2.32\times10^{-5}$
& $1.356\times10^{-2} \pm 8.20\times10^{-3}$
& $1.023\times10^{-4} \pm 3.72\times10^{-5}$
& $3.293\times10^{-3} \pm 1.96\times10^{-3}$ \\
\midrule
P2INN
& $1.420\times10^{1} \pm 1.76\times10^{1}$
& $1.492\times10^{1} \pm 1.82\times10^{1}$
& $1.556\times10^{1} \pm 1.89\times10^{1}$
& $1.489\times10^{1} \pm 1.82\times10^{1}$ \\
FiLM
& $5.653\times10^{-1} \pm 2.53\times10^{-1}$
& $5.844\times10^{-1} \pm 3.75\times10^{-1}$
& $6.338\times10^{-1} \pm 3.95\times10^{-1}$
& $5.959\times10^{-1} \pm 3.36\times10^{-1}$ \\
HyperPINN
& $9.884\times10^{-2} \pm 1.34\times10^{-2}$
& $7.079\times10^{-2} \pm 2.80\times10^{-2}$
& $1.905\times10^{-1} \pm 6.38\times10^{-2}$
& $1.271\times10^{-1} \pm 3.13\times10^{-2}$ \\

\midrule
P2INN+JITA
& $2.234\times10^{-2} \pm 3.04\times10^{-3}$
& $1.164\times10^{-1} \pm 1.08\times10^{-2}$
& $1.491\times10^{-1} \pm 6.60\times10^{-3}$
& $9.302\times10^{-2} \pm 4.64\times10^{-3}$ \\
FiLM+JITA
& $1.059\times10^{-2} \pm 1.96\times10^{-5}$
& $6.144\times10^{-2} \pm 4.33\times10^{-5}$
& $1.673\times10^{-1} \pm 1.37\times10^{-4}$
& $8.239\times10^{-2} \pm 5.92\times10^{-5}$ \\
HyperPINN+JITA
& $1.058\times10^{-2} \pm 1.67\times10^{-5}$
& $6.135\times10^{-2} \pm 4.21\times10^{-5}$
& $1.669\times10^{-1} \pm 1.06\times10^{-4}$
& $8.221\times10^{-2} \pm 5.26\times10^{-5}$ \\

\midrule
DeepONet
& $4.143\times10^{-2} \pm 4.86\times10^{-3}$
& $7.284\times10^{-2} \pm 1.82\times10^{-3}$
& $1.698\times10^{-1} \pm 2.97\times10^{-4}$
& $9.782\times10^{-2} \pm 2.40\times10^{-3}$ \\
FNO
& $3.353\times10^{-2} \pm 8.97\times10^{-3}$
& $1.004\times10^{-1} \pm 1.27\times10^{-2}$
& $3.046\times10^{-2} \pm 1.78\times10^{-2}$
& $4.829\times10^{-2} \pm 9.87\times10^{-3}$ \\
PINO
& $1.584\times10^{-1} \pm 5.21\times10^{-2}$
& $1.845\times10^{-1} \pm 1.61\times10^{-1}$
& $6.429\times10^{-1} \pm 1.20\times10^{0}$
& $3.492\times10^{-1} \pm 4.97\times10^{-1}$ \\
\midrule
MMAML
& $2.758\times10^{-2} \pm 8.88\times10^{-3}$
& $7.106\times10^{-2} \pm 6.08\times10^{-3}$
& $1.585\times10^{-1} \pm 4.42\times10^{-3}$
& $8.780\times10^{-2} \pm 5.31\times10^{-3}$ \\
\midrule
\textbf{RAML}
& $\mathbf{2.813\times10^{-6} \pm 3.20\times10^{-6}}$
& $\mathbf{2.342\times10^{-6} \pm 1.88\times10^{-6}}$
& $\mathbf{3.618\times10^{-6} \pm 1.91\times10^{-6}}$
& $\mathbf{3.007\times10^{-6} \pm 2.15\times10^{-6}}$ \\
\bottomrule
\end{tabular}
}
\end{table*}

\begin{table*}[t]
\centering
\caption{Performance on the continuous Helmholtz benchmark with overlapping
training distributions. The two task groups occupy $\gamma\in[0,0.6]$ and
$\gamma\in[0.4,1]$, respectively, producing an overlapping region
$\gamma\in[0.4,0.6]$.
Results are MSE mean $\pm$ standard deviation over five runs.}
\label{tab:helmholtz_continuous_overlap}
\small
\setlength{\tabcolsep}{5pt}
\resizebox{0.99\linewidth}{!}{
\begin{tabular}{lcccc}
\toprule
Method
& A-only MSE
& Overlap MSE
& B-only MSE
& Overall MSE \\
\midrule

MMoE
& $1.891\times10^{-2} \pm 6.38\times10^{-3}$
& $6.480\times10^{-2} \pm 2.12\times10^{-3}$
& $1.690\times10^{-1} \pm 3.84\times10^{-4}$
& $8.703\times10^{-2} \pm 3.08\times10^{-3}$ \\

PLE
& $3.556\times10^{-3} \pm 3.12\times10^{-3}$
& $1.475\times10^{-2} \pm 1.87\times10^{-2}$
& $3.664\times10^{-2} \pm 5.07\times10^{-2}$
& $1.882\times10^{-2} \pm 2.48\times10^{-2}$ \\

SoftMoE
& $8.910\times10^{-5} \pm 5.39\times10^{-5}$
& $7.340\times10^{-5} \pm 4.56\times10^{-5}$
& $1.254\times10^{-4} \pm 1.14\times10^{-4}$
& $9.917\times10^{-5} \pm 7.44\times10^{-5}$ \\

\midrule

MMoE+JITA
& $1.104\times10^{-2} \pm 7.18\times10^{-5}$
& $6.203\times10^{-2} \pm 1.84\times10^{-4}$
& $1.690\times10^{-1} \pm 5.41\times10^{-4}$
& $8.335\times10^{-2} \pm 2.53\times10^{-4}$ \\

PLE+JITA
& $1.091\times10^{-2} \pm 5.13\times10^{-5}$
& $6.191\times10^{-2} \pm 9.38\times10^{-5}$
& $1.691\times10^{-1} \pm 4.20\times10^{-4}$
& $8.333\times10^{-2} \pm 1.90\times10^{-4}$ \\

SoftMoE+JITA
& $5.464\times10^{-5} \pm 1.36\times10^{-5}$
& $1.176\times10^{-4} \pm 5.66\times10^{-5}$
& $1.346\times10^{-4} \pm 6.23\times10^{-5}$
& $1.001\times10^{-4} \pm 3.89\times10^{-5}$ \\

\midrule

P2INN
& $1.067\times10^{1} \pm 6.27\times10^{0}$
& $1.110\times10^{1} \pm 6.58\times10^{0}$
& $1.151\times10^{1} \pm 6.78\times10^{0}$
& $1.109\times10^{1} \pm 6.54\times10^{0}$ \\

FiLM
& $6.465\times10^{-1} \pm 2.23\times10^{-1}$
& $5.870\times10^{-1} \pm 1.57\times10^{-1}$
& $5.867\times10^{-1} \pm 1.57\times10^{-1}$
& $6.096\times10^{-1} \pm 1.56\times10^{-1}$ \\

HyperPINN
& $1.136\times10^{-1} \pm 5.43\times10^{-2}$
& $9.119\times10^{-2} \pm 5.55\times10^{-2}$
& $2.420\times10^{-1} \pm 1.33\times10^{-1}$
& $1.572\times10^{-1} \pm 6.71\times10^{-2}$ \\

\midrule

P2INN+JITA
& $5.239\times10^{-2} \pm 2.48\times10^{-2}$
& $7.824\times10^{-2} \pm 2.05\times10^{-2}$
& $1.543\times10^{-1} \pm 1.14\times10^{-2}$
& $9.735\times10^{-2} \pm 1.77\times10^{-2}$ \\

FiLM+JITA
& $1.059\times10^{-2} \pm 2.57\times10^{-5}$
& $6.140\times10^{-2} \pm 3.90\times10^{-5}$
& $1.673\times10^{-1} \pm 1.03\times10^{-4}$
& $8.240\times10^{-2} \pm 4.30\times10^{-5}$ \\

HyperPINN+JITA
& $1.059\times10^{-2} \pm 2.08\times10^{-5}$
& $6.135\times10^{-2} \pm 5.31\times10^{-5}$
& $1.669\times10^{-1} \pm 1.30\times10^{-4}$
& $8.223\times10^{-2} \pm 6.67\times10^{-5}$ \\

\midrule

DeepONet
& $4.091\times10^{-2} \pm 5.33\times10^{-3}$
& $7.241\times10^{-2} \pm 1.94\times10^{-3}$
& $1.697\times10^{-1} \pm 3.42\times10^{-4}$
& $9.749\times10^{-2} \pm 2.62\times10^{-3}$ \\

FNO
& $2.418\times10^{-2} \pm 1.28\times10^{-2}$
& $3.488\times10^{-2} \pm 2.23\times10^{-2}$
& $2.634\times10^{-2} \pm 1.25\times10^{-2}$
& $2.755\times10^{-2} \pm 1.41\times10^{-2}$ \\

PINO
& $9.948\times10^{-1} \pm 8.40\times10^{-1}$
& $1.928\times10^{0} \pm 2.20\times10^{0}$
& $3.715\times10^{0} \pm 4.50\times10^{0}$
& $2.253\times10^{0} \pm 2.55\times10^{0}$ \\
\midrule
MMAML
& $2.865\times10^{-2} \pm 5.34\times10^{-3}$
& $6.639\times10^{-2} \pm 4.46\times10^{-3}$
& $1.602\times10^{-1} \pm 6.49\times10^{-3}$
& $8.776\times10^{-2} \pm 4.01\times10^{-3}$ \\

\midrule

\textbf{RAML}
& $\mathbf{2.049\times10^{-6} \pm 1.51\times10^{-6}}$
& $\mathbf{1.550\times10^{-6} \pm 9.00\times10^{-7}}$
& $\mathbf{3.952\times10^{-6} \pm 2.28\times10^{-6}}$
& $\mathbf{2.656\times10^{-6} \pm 1.58\times10^{-6}}$ \\

\bottomrule
\end{tabular}
}
\end{table*}

\subsection{Generalization across continuous and overlapping regimes}
\label{subsec:continuous_overlap}

To examine whether RAML remains effective when regime boundaries are not clearly separated, we construct a controlled Helmholtz benchmark with a continuous transition between two qualitatively different solution structures. We consider

\vspace{-3mm}
{
\setlength{\abovedisplayskip}{0pt}
\setlength{\belowdisplayskip}{3pt}
\setlength{\abovedisplayshortskip}{0pt}
\setlength{\belowdisplayshortskip}{3pt}

\begin{equation}
u_{xx} + u_{yy} + k^2 u = g(x,y;\tau),\qquad (x,y)\in[-1,1]^2, \nonumber
\end{equation}
}
\par\noindent
with homogeneous Dirichlet boundary conditions and fixed $k=3$.
We generate tasks $\tau := (\gamma,k)$ by defining 
$g(x,y;\tau) = (1-\gamma)(k^2-8\pi^2)u_A + \gamma(k^2-72\pi^2)u_B$,
where $u_A(x,y)=\sin(2\pi x)\sin(2\pi y)$, and $u_B(x,y)=\sin(6\pi x)\sin(6\pi y)$, 
which yields the continuous solution
$u(x,y;\tau)
=
(1-\gamma)u_A(x,y)+\gamma u_B(x,y)$. 
The two endpoint solutions are
$u_A$ and$u_B$,
representing low- and high-frequency spatial structures, respectively.
Thus, varying \(\gamma\) continuously transforms the solution from the regime A to the regime B without introducing a discontinuity in the underlying PDE family.

Table~\ref{tab:helmholtz_continuous_separated} shows that in the continuous separated-end setting, RAML achieves the lowest error by a large margin, with a transition MSE of $2.34\times10^{-6}$ and an overall MSE of $3.01\times10^{-6}$. In comparison, the second-best SoftMoE obtains $5.32\times10^{-3}$ in the held-out transition region and exhibits a pronounced degradation relative to its regime A and B regions. In contrast, RAML maintains consistently low error across the entire continuous task family, demonstrating strong generalization through the unseen transition.

Table~\ref{tab:helmholtz_continuous_overlap} shows that with overlapping training distributions, RAML remains the most accurate method, achieving an overlap-region MSE of $1.55\times10^{-6}$ and an overall MSE of $2.66\times10^{-6}$. Moreover, adding the fixed JITA readout does not consistently improve the competing architectures. Together, these results show that RAML remains accurate under both unseen continuous transitions and overlapping task distributions, while competing routing-based methods are more sensitive to training coverage near the regime boundary.

\begin{table*}[t]
\centering
\scriptsize
\renewcommand{\arraystretch}{0.9}
\setlength{\tabcolsep}{2.0pt}

\caption{Ablation studies of RAML on task encoder inputs and feature dimension.}
\label{tab:dr_ablation_side_by_side}

\begin{subtable}[t]{0.57\textwidth}
\vspace{-2mm}
\centering
\caption{Effect of task encoder inputs}
\label{tab:ablation_task_inputs}

\resizebox{\linewidth}{!}{
\begin{tabular}{lcccc}
\toprule
\multirow{2}{*}{\shortstack{\# BC\\samples}} &
\multicolumn{2}{c}{Group A (unseen)} &
\multicolumn{2}{c}{Group B (unseen)} \\
\cmidrule(lr){2-3}\cmidrule(lr){4-5}
& MAE$\downarrow$ & MSE$\downarrow$
& MAE$\downarrow$ & MSE$\downarrow$ \\
\midrule

\multicolumn{5}{l}{\textit{Panel A: With task parameters ($\tau$ + BC)}} \\
0  & \bm{$5.17\times 10^{-4}$} & \bm{$5.35\times 10^{-7}$}
   & \bm{$5.54\times 10^{-3}$} & \bm{$5.75\times 10^{-5}$} \\
4  & $8.20\times 10^{-4}$ & $1.13\times 10^{-6}$
   & $6.11\times 10^{-3}$ & $6.79\times 10^{-5}$ \\
8  & $8.34\times 10^{-4}$ & $1.17\times 10^{-6}$
   & $5.89\times 10^{-3}$ & $6.26\times 10^{-5}$ \\
16 & $5.82\times 10^{-4}$ & $6.28\times 10^{-7}$
   & $6.10\times 10^{-3}$ & $6.84\times 10^{-5}$ \\
32 & $8.93\times 10^{-4}$ & $1.34\times 10^{-6}$
   & $5.74\times 10^{-3}$ & $6.00\times 10^{-5}$ \\

\midrule
\multicolumn{5}{l}{\textit{Panel B: Without task parameters (BC only)}} \\
4  & $8.25\times 10^{-4}$ & $1.15\times 10^{-6}$
   & $6.04\times 10^{-3}$ & $6.60\times 10^{-5}$ \\
8  & $8.29\times 10^{-4}$ & $1.16\times 10^{-6}$
   & $6.07\times 10^{-3}$ & $6.69\times 10^{-5}$ \\
16 & $8.36\times 10^{-4}$ & $1.18\times 10^{-6}$
   & $6.09\times 10^{-3}$ & $6.74\times 10^{-5}$ \\
32 & $8.70\times 10^{-4}$ & $1.27\times 10^{-6}$
   & $5.99\times 10^{-3}$ & $6.52\times 10^{-5}$ \\
\bottomrule
\end{tabular}
}
\end{subtable}
\hfill
\begin{subtable}[t]{0.39\textwidth}
\vspace{-2mm}
\centering
\caption{Effect of feature dimension $H$}
\label{tab:ablation_feature_dim}

\resizebox{\linewidth}{!}{
\begin{tabular}{lcccc}
\toprule
\multirow{2}{*}{\shortstack{Feature\\dim. $H$}} &
\multicolumn{2}{c}{Group A} &
\multicolumn{2}{c}{Group B} \\
\cmidrule(lr){2-3}\cmidrule(lr){4-5}
& MAE$\downarrow$ & MSE$\downarrow$
& MAE$\downarrow$ & MSE$\downarrow$ \\
\midrule
16  & $1.14\times 10^{-2}$ & $2.92\times 10^{-4}$
    & $3.62\times 10^{-2}$ & $2.41\times 10^{-3}$ \\
32  & $3.30\times 10^{-3}$ & $2.06\times 10^{-5}$
    & $2.43\times 10^{-2}$ & $1.02\times 10^{-3}$ \\
64  & $5.17\times 10^{-4}$ & $5.35\times 10^{-7}$
    & $5.54\times 10^{-3}$ & $5.75\times 10^{-5}$ \\
128 & $1.49\times 10^{-4}$ & $4.98\times 10^{-8}$
    & $1.42\times 10^{-3}$ & $4.47\times 10^{-6}$ \\
256 & $5.89\times 10^{-5}$ & $8.21\times 10^{-9}$
    & $4.85\times 10^{-5}$ & $5.62\times 10^{-7}$ \\
\bottomrule
\end{tabular}
}
\end{subtable}

\vspace{-3mm}
\end{table*}

\begin{wrapfigure}{r}{15.2em}
  \centering
  \vspace{-7mm}
  \includegraphics[width=0.4\textwidth]{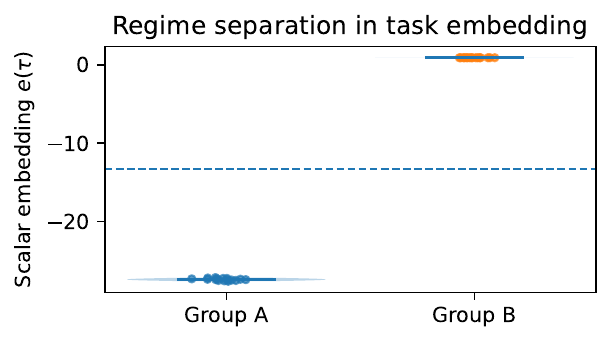}
  \caption{Regime separation in RAML task embedding $e(\tau)$. The dashed line indicates the midpoint threshold $t^\star=(\mu_A+\mu_B)/2$.}
  \label{fig:regime_violin}
  \vspace{-7mm}
\end{wrapfigure}

\vspace{-1mm}
\subsection{Ablation studies}
\label{subsec:ab}
\vspace{-1mm}

\textbf{Regime Separation in RAML.}
A central design choice in RAML is to induce \emph{regime-adaptive} behavior through a task-conditioning embedding $e(\tau)$.
To validate the effect of the parameter encoder, we restrict $e(\tau)$ to one dimension making the learned task representation directly interpretable: if RAML captures the bi-regime structure of the task distribution, then the scalar values $\{e(\tau)\}$ should exhibit separation between the two regimes.
We evaluate $e(\tau)$ for all tasks in both regimes, and visualize the empirical distribution of $e(\tau)$.
In Fig.~\ref{fig:regime_violin}, we can see that the learned scalar embedding $e(\tau)$ forms two well-separated clusters corresponding to Group~A and Group~B, revealing that RAML discovers regime structure directly from task-level supervision.
This separation supports the hypothesis that RAML mitigates negative transfer by conditioning its behavior on a regime signal rather than forcing a single shared representation to explain both regimes.

\begin{figure*}[t]
    \centering

    \begin{subfigure}[t]{0.32\textwidth}
        \centering
        \includegraphics[width=\linewidth]{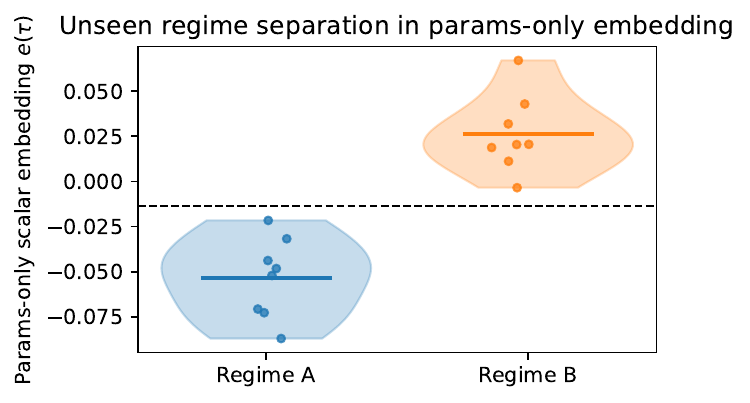}
        \caption{Params only.}
        \label{fig:params_only}
    \end{subfigure}
    \hfill
    \begin{subfigure}[t]{0.32\textwidth}
        \centering
        \includegraphics[width=\linewidth]{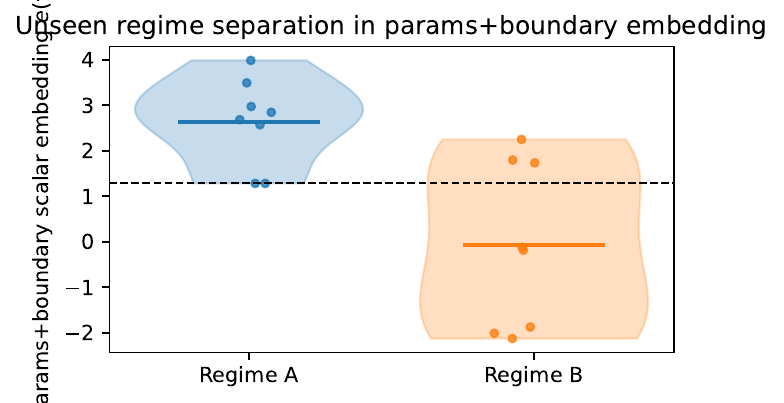}
        \caption{Params + boundary.}
        \label{fig:params_boundary}
    \end{subfigure}
    \hfill
    \begin{subfigure}[t]{0.32\textwidth}
        \centering
        \includegraphics[width=\linewidth]{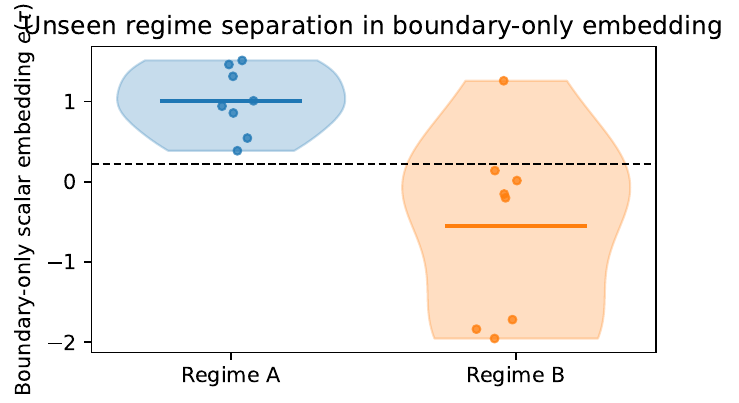}
        \caption{Boundary only.}
        \label{fig:boundary_only}
    \end{subfigure}

    \caption{Effect of task encoder inputs on regime separation for the 6D parametric diffusion-reaction benchmark.}
    \label{fig:task_encoder_inputs}
    \vspace{-5mm}
\end{figure*}

\noindent
\textbf{Effect of Task Encoder Inputs.}
We investigate three kinds of task-encoder inputs on 6D parametric diffusion-reaction equation: (i) task parameters only, (ii) boundary points only, and (iii) task parameters and boundary points. Fig.~\ref{fig:task_encoder_inputs} and Table~\ref{tab:ablation_task_inputs} show that task parameters alone give both the clearest regime separation and the best predictive performance. Furthermore, the boundary-only input still yields visible regime separation and only modestly worse performance, showing that RAML is not restricted to the setting where explicit task parameters are available.

\noindent
\textbf{Effect of the Feature Dimension $H$.}
We investigate the feature dimension $H$ of the task-conditioned representation in RAML on the 6D parametric diffusion-reaction equation. According to Table~\ref{tab:ablation_feature_dim}, we observe a monotonic performance improvement as $H$ increases indicating that a larger feature space gives the just-in-time adaptation more capacity to fit the regime-dependent solution family.

\vspace{-1mm}
\section{Limitations}
\vspace{-1mm}

Although RAML improves generalization across the heterogeneous task distributions considered above, several limitations remain. First, its regime-adaptive behavior depends on an informative task representation. When explicit task parameters are unavailable, embeddings inferred from sparse or ambiguous context observations may not sufficiently identify the underlying task; consistent with this limitation, the boundary-only variant performs moderately worse than conditioning on explicit task parameters. Second, RAML still relies on a finite-capacity shared task-conditioned representation. The feature-dimension ablation shows that reducing this capacity degrades performance, suggesting that highly complex or strongly separated solution families may require substantially larger representations. Third, the just-in-time adaptation for nonlinear PDEs relies on iterative linearization, and its performance may deteriorate for strongly nonlinear or poorly conditioned problems when a small fixed number of inner iterations is insufficient. Finally, our experiments focus on controlled parameterized ODE/PDE benchmarks, and further evaluation on high-dimensional, noisy, irregular-domain, and real-world scientific problems is needed to establish the scalability and robustness of RAML.

\vspace{-1mm}
\section{Conclusion}
\vspace{-1mm}

In this paper, we considered physics-informed meta-learning for parameterized PDE families under \emph{multi-regime} task distributions, where a single meta-learner suffers from negative transfer.
To address this challenge, we proposed \textbf{RAML}, a regime-adaptive physics-informed meta-learning framework that performs \emph{just-in-time} physics adaptation by conditioning a shared coordinate representation on learned task embeddings through a nonlinear fusion network.
This design is a soft and more expressive alternative to MoE. 
We further introduced two geometry-aware measures for analyzing task-specific adaptation. PDE--constraint compatibility characterizes the within-task interaction between PDE- and constraint-induced adaptation components and is related to the optimal adaptation objective and, under additional assumptions, to a conditional lower bound on prediction error. Adaptation-geometry divergence instead compares complete task-specific adaptation landscapes through their curvature matrices and adapted optima, providing a diagnostic of cross-task and cross-regime mismatch.
Across four multi-regime PDE benchmarks, RAML improves cross-regime generalization and yields more reliable adaptation under heterogeneous task distributions. 
Nevertheless, RAML remains dependent on informative task representations and sufficient feature capacity, while its iterative extension to strongly nonlinear PDEs and its robustness under substantial distribution shift require further investigation.
In the future, we will extend RAML to broader PDE classes, enriching task descriptors beyond low-dimensional parameters, and combining continuous task conditioning with uncertainty-aware conditional computation to further improve robustness under severe multimodality. Developing the theory that links PDE--constraint geometry to optimization dynamics and generalization across regimes is another important avenue.

\backmatter




\vspace{-1mm}
\section*{Declarations}
\vspace{-1mm}

\noindent
\textbf{Funding} This research is partly supported by the National Research Foundation, Singapore under its NRF AI-for-Science (AI4S) Challenge Grant (Award NRF-AI4SCH-2025-0007). Any opinions, findings and conclusions or recommendations expressed in this material are those of the author(s) and do not reflect the views of National Research Foundation, Singapore. MS was supported by JST ASPIRE Grant Number JPMJAP2405.

\noindent
\textbf{Conflict of interest} The authors have no financial or non-financial interests to disclose that are relevant to the content of this article.

\noindent
\textbf{Ethics approval and consent to participate} Not applicable.

\noindent
\textbf{Consent for publication} Not applicable.

\noindent
\textbf{Data availability} All datasets used in this work are available online and clearly described.

\noindent
\textbf{Materials availability} Not applicable.

\noindent
\textbf{Code availability} The code will be made available at \url{https://github.com/zhlfmyzhh/RAML} after publication.

\noindent
\textbf{Author contribution} Idea: LZ; Methodology (including literature review): LZ; Experiment: LZ;
Writing - original draft: LZ; Writing - comments/edits: all; Supervision: JCW, CCO, YO, IWT, and MS.

\begin{appendices}
\vspace{-1mm}
\section{Research methods}
\vspace{-1mm}

\subsection{Proof 1}
\vspace{-1mm}

\begin{proof}
Since $a$ and $b$ are nonzero and $G$ is SPD, $\|a\|_G>0$ and $\|b\|_G>0$. Thus, $\cos_G(a,b)<0$ implies $\langle a,b\rangle_G<0$.
Using bilinearity,
\[
\|a+b\|_G^2
=(a+b)^\top G (a+b)
=\|a\|_G^2+\|b\|_G^2+2\langle a,b\rangle_G.
\]
Since $\langle a,b\rangle_G<0$, 
$\|a+b\|_G^2<\|a\|_G^2+\|b\|_G^2$, proving the second inequality.

For the first inequality, compute
\[
\begin{aligned}
(\|a\|_G+\|b\|_G)^2-\|a+b\|_G^2
&=2\|a\|_G\|b\|_G-2\langle a,b\rangle_G \\
&=2\|a\|_G\|b\|_G\bigl(1-\cos_G(a,b)\bigr) > 0 .
\end{aligned}
\]
so $\|a+b\|_G<\|a\|_G+\|b\|_G$.

Finally, define the $G$-projection of $a$ onto $\mathrm{span}\{b\}$ by
$\mathrm{proj}^{(G)}_{b}(a)=\gamma\, b$, where $\gamma$ minimizes
$\|a-\gamma b\|_G^2$. Expanding,
\vspace{-1mm}
\[
\|a-\gamma b\|_G^2
=\langle a,a\rangle_G-2\gamma\langle a,b\rangle_G+\gamma^2\langle b,b\rangle_G,
\]
and differentiating w.r.t.\ $\gamma$ gives the unique minimizer
\[
\gamma=\frac{\langle a,b\rangle_G}{\langle b,b\rangle_G},
\qquad\text{hence}\qquad
\mathrm{proj}^{(G)}_{b}(a)=\frac{\langle a,b\rangle_G}{\langle b,b\rangle_G}\,b.
\]
Since $G$ is symmetric positive definite, which implies $\langle b,b\rangle_G=b^\top G b>0$, the assumption
$\langle a,b\rangle_G<0$ yields $\gamma<0$, i.e., $a$ has a negative component
along $b$ in the $G$-geometry, consistent with the negative cross-term
$2\langle a,b\rangle_G$ above.
\end{proof}

\vspace{-5mm}
\subsection{Proof 2}
\vspace{-1mm}

\begin{proof}
By definition,

$$
w_{\mathrm{PDE},\tau}^{\star,\theta}
=
(G_\tau^\theta)^{-1}
r_{\mathrm{PDE},\tau}^\theta,
\qquad
w_{\mathrm C,\tau}^{\star,\theta}
=
(G_\tau^\theta)^{-1}
r_{\mathrm C,\tau}^\theta.
$$

Therefore,

$$
\left\langle
w_{\mathrm{PDE},\tau}^{\star,\theta},
w_{\mathrm C,\tau}^{\star,\theta}
\right\rangle_{G_\tau^\theta}
=
(r_{\mathrm{PDE},\tau}^\theta)^\top
(G_\tau^\theta)^{-1}
r_{\mathrm C,\tau}^\theta.
$$

Similarly,

$$
\left\|
w_{\mathrm{PDE},\tau}^{\star,\theta}
\right\|_{G_\tau^\theta}^2
=
(r_{\mathrm{PDE},\tau}^\theta)^\top
(G_\tau^\theta)^{-1}
r_{\mathrm{PDE},\tau}^\theta,
$$

and

$$
\left\|
w_{\mathrm C,\tau}^{\star,\theta}
\right\|_{G_\tau^\theta}^2
=
(r_{\mathrm C,\tau}^\theta)^\top
(G_\tau^\theta)^{-1}
r_{\mathrm C,\tau}^\theta.
$$

Substituting these expressions into the definition of
$C_\theta(\tau)$ gives

$$
C_\theta(\tau)
=
\cos_{(G_\tau^\theta)^{-1}}
\left(
r_{\mathrm{PDE},\tau}^\theta,
r_{\mathrm C,\tau}^\theta
\right).
$$

\end{proof}

\vspace{-5mm}
\subsection{Proof 3}
\vspace{-1mm}

\begin{proof}
Expanding the ridge least-squares objective gives

$$
\mathcal J_\tau(w)
=
w^\top G w
-2r^\top w
+B_\tau,
$$

where

$$
r=r_{\mathrm{PDE}}+r_{\mathrm C},
\qquad
B_\tau
=
\|b_{\mathrm{PDE}}\|_2^2
+
\lambda\|b_{\mathrm C}\|_2^2.
$$

Since the minimizer satisfies

$$
w^\star=G^{-1}r,
\qquad
Gw^\star=r,
$$

we obtain

$$
\begin{aligned}
\mathcal J_\tau(w^\star)
&=
(w^\star)^\top G w^\star
-2r^\top w^\star
+B_\tau\\
&=
B_\tau-\|w^\star\|_G^2.
\end{aligned}
$$

Using

$$
w^\star
=
w^\star_{\mathrm{PDE}}
+
w^\star_{\mathrm C},
$$

we have

$$
\begin{aligned}
\|w^\star\|_G^2
&=
\|w^\star_{\mathrm{PDE}}\|_G^2
+
\|w^\star_{\mathrm C}\|_G^2
+
2
\left\langle
w^\star_{\mathrm{PDE}},
w^\star_{\mathrm C}
\right\rangle_G\\
&=
\alpha_\tau^2
+
\beta_\tau^2
+
2\alpha_\tau\beta_\tau C_\theta(\tau).
\end{aligned}
$$

Substituting this expression into the optimal objective yields

$$
\mathcal J_\tau(w^\star)
=
B_\tau
-\alpha_\tau^2
-\beta_\tau^2
-2\alpha_\tau\beta_\tau C_\theta(\tau).
$$

For fixed $\alpha_\tau$ and $\beta_\tau$, relative to the orthogonal case
$C_\theta(\tau)=0$, negative compatibility therefore incurs the additional
penalty

$$
\Delta_{\mathrm{neg}}(\tau)
=
2\alpha_\tau\beta_\tau
|C_\theta(\tau)|,
\qquad
C_\theta(\tau)<0.
$$

Similarly, relative to perfect alignment $C_\theta(\tau)=1$,

$$
\Delta_{\mathrm{PC}}(\tau)
=
2\alpha_\tau\beta_\tau
\left(1-C_\theta(\tau)\right).
$$

\end{proof}

\vspace{-5mm}
\subsection{Proof 4}
\vspace{-1mm}

\begin{proof}
For tasks $\tau_i$ and $\tau_j$, recall that the auxiliary adaptation distributions are

$$
q_i
=
\mathcal N
\left(
w_i^\star,G_i^{-1}
\right),
\qquad
q_j
=
\mathcal N
\left(
w_j^\star,G_j^{-1}
\right).
$$

For two $H$-dimensional Gaussian distributions
$\mathcal N(\mu_i,\Sigma_i)$ and
$\mathcal N(\mu_j,\Sigma_j)$, the KL divergence is

$$
D_{\mathrm{KL}}(i\|j)
=
\frac{1}{2}
\left[
\operatorname{tr}
\left(
\Sigma_j^{-1}\Sigma_i
\right)
+
(\mu_j-\mu_i)^\top
\Sigma_j^{-1}
(\mu_j-\mu_i)
-H
+
\log
\frac{\det\Sigma_j}{\det\Sigma_i}
\right].
$$

Substituting

$$
\mu_i=w_i^\star,
\qquad
\mu_j=w_j^\star,
\qquad
\Sigma_i=G_i^{-1},
\qquad
\Sigma_j=G_j^{-1},
$$

and defining

$$
\Delta w_{ij}
=
w_i^\star-w_j^\star,
$$

gives

$$
D_{\mathrm{KL}}(q_i\|q_j)
=
\frac{1}{2}
\left[
\operatorname{tr}
\left(
G_jG_i^{-1}
\right)
+
\Delta w_{ij}^\top
G_j
\Delta w_{ij}
-H
+
\log
\frac{\det G_i}{\det G_j}
\right].
$$

Similarly,

$$
D_{\mathrm{KL}}(q_j\|q_i)
=
\frac{1}{2}
\left[
\operatorname{tr}
\left(
G_iG_j^{-1}
\right)
+
\Delta w_{ij}^\top
G_i
\Delta w_{ij}
-H
+
\log
\frac{\det G_j}{\det G_i}
\right].
$$

By Definition~\ref{def:adaptation_geometry_divergence},

$$
D_{\mathrm{AG},\theta}(\tau_i,\tau_j)
=
\frac{1}{2}
\left[
D_{\mathrm{KL}}(q_i\|q_j)
+
D_{\mathrm{KL}}(q_j\|q_i)
\right].
$$

The two log-determinant terms cancel, yielding

$$
D_{\mathrm{AG},\theta}(\tau_i,\tau_j)
=
\frac{1}{4}
\left[
\operatorname{tr}
\left(
G_jG_i^{-1}
+
G_iG_j^{-1}
\right)
-2H
+
\Delta w_{ij}^\top
(G_i+G_j)
\Delta w_{ij}
\right],
$$

which proves the closed-form expression.

The symmetry

$$
D_{\mathrm{AG},\theta}(\tau_i,\tau_j)
=
D_{\mathrm{AG},\theta}(\tau_j,\tau_i)
$$

follows immediately from its definition as the average of the two directional KL divergences. Nonnegativity also follows from the nonnegativity of KL divergence.

The two terms in the decomposition are individually nonnegative. First, since $G_i+G_j$ is SPD,

$$
D_{\mathrm{opt},\theta}(\tau_i,\tau_j)
=
\frac{1}{4}
\Delta w_{ij}^\top
(G_i+G_j)
\Delta w_{ij}
\geq 0,
$$

with equality if and only if

$$
\Delta w_{ij}=0,
$$

i.e.,

$$
w_i^\star=w_j^\star.
$$

For the geometry term, define the SPD matrix

$$
M
=
G_i^{-1/2}G_jG_i^{-1/2}.
$$

By cyclic invariance of the trace,

$$
\operatorname{tr}(G_jG_i^{-1})
=
\operatorname{tr}(M),
\qquad
\operatorname{tr}(G_iG_j^{-1})
=
\operatorname{tr}(M^{-1}).
$$

Let ${\lambda_h}_{h=1}^{H}$ denote the positive eigenvalues of $M$. Then

$$
\begin{aligned}
D_{\mathrm{geom},\theta}(\tau_i,\tau_j)
&=
\frac{1}{4}
\left[
\operatorname{tr}(M)
+
\operatorname{tr}(M^{-1})
-2H
\right]
\\
&=
\frac{1}{4}
\sum_{h=1}^{H}
\left(
\lambda_h
+
\lambda_h^{-1}
-2
\right).
\end{aligned}
$$

Since, for every $\lambda_h>0$,

$$
\lambda_h+\lambda_h^{-1}\geq2,
$$

we have

$$
D_{\mathrm{geom},\theta}(\tau_i,\tau_j)\geq0.
$$

Equality holds if and only if $\lambda_h=1$ for every $h$, which implies

$$
M=I
$$

and hence

$$
G_i=G_j.
$$

Therefore,

$$
D_{\mathrm{AG},\theta}(\tau_i,\tau_j)=0
$$

if and only if both

$$
G_i=G_j
$$

and

$$
w_i^\star=w_j^\star.
$$

\end{proof}

\vspace{-5mm}
\subsection{Nonlinear extension via Picard least-squares}
\label{app:nonlinear_picard}
\vspace{-1mm}

\paragraph{Semilinear extension.}
Let $\mathcal X:=\Omega\times[0,T]$ and $z:=(x,t)\in\mathcal X$.
We consider the semilinear PDE
\vspace{-2mm}
{
\setlength{\abovedisplayskip}{0pt}
\setlength{\belowdisplayskip}{3pt}
\setlength{\abovedisplayshortskip}{0pt}
\setlength{\belowdisplayshortskip}{3pt}

\begin{equation}
\label{eq:problem_nonlinear_pde}
\mathcal L_\tau[u](z)+\rho_\tau(z,u(z))\,u(z)=h(z;\tau),
\qquad z\in\mathcal X,
\end{equation}
}
with the same initial and boundary conditions as in Eq.~\eqref{eq:problem}.
Here $\mathcal L_\tau$ is linear in $u$, while $\rho_\tau(z,u)$ is a nonlinear scalar coefficient.
As in the linear case, we represent the solution by
\vspace{-2mm}
\[
u_{w,\theta}(z):=\phi_\theta(z)^\top w.
\]
Given the current iterate
\[
u^{(k)}(z):=\phi_\theta(z)^\top w^{(k)},
\]
we freeze the nonlinear coefficient at $u^{(k)}$ and define the frozen operator
\vspace{-2mm}
{
\setlength{\abovedisplayskip}{0pt}
\setlength{\belowdisplayskip}{3pt}
\setlength{\abovedisplayshortskip}{0pt}
\setlength{\belowdisplayshortskip}{3pt}

\begin{equation}
\label{eq:frozen_operator_tau_app}
\mathcal N_\tau^{(k)}[v](z)
:=
\mathcal L_\tau[v](z)+\rho_\tau(z,u^{(k)}(z))\,v(z).
\end{equation}
}
The constraint blocks $A_{\mathrm{C}}(\tau)$ and $b_{\mathrm{C}}(\tau)$ remain unchanged from the linear case, while the PDE block becomes
\begin{equation}
\label{eq:Apde_nonlinear_k_app}
A_{\mathrm{PDE}}^{(k)}(\tau)
:=
[\mathcal N_\tau^{(k)}[\phi_\theta]]_{\mathcal D_f}.
\end{equation}
The $k$-th inner update is then obtained by
\vspace{-2mm}
{
\setlength{\abovedisplayskip}{0pt}
\setlength{\belowdisplayskip}{3pt}
\setlength{\abovedisplayshortskip}{0pt}
\setlength{\belowdisplayshortskip}{3pt}

\begin{equation}
\label{eq:obj_meta_nonlinear_tau_app}
w^{(k+1)}(\tau)
=
\arg\min_{w\in\mathbb{R}^H}
\|A_{\mathrm{PDE}}^{(k)}(\tau)w-b_{\mathrm{PDE}}(\tau)\|_2^2
+\lambda\|A_{\mathrm{C}}(\tau)w-b_{\mathrm{C}}(\tau)\|_2^2
+\mu\|w\|_2^2.
\end{equation}
}
\vspace{-1mm}
Since Eq.~\eqref{eq:obj_meta_nonlinear_tau_app} is a ridge regression problem, each Picard step still admits the closed-form update
{
\setlength{\abovedisplayskip}{0pt}
\setlength{\belowdisplayskip}{3pt}
\setlength{\abovedisplayshortskip}{0pt}
\setlength{\belowdisplayshortskip}{3pt}

\begin{equation}
\label{eq:w_opt_nonlinear_tau_app}
w^{(k+1)}(\tau)=(G^{(k)}(\tau))^{-1}r^{(k)}(\tau),
\end{equation}
}
where
\vspace{-3mm}
{
\setlength{\abovedisplayskip}{0pt}
\setlength{\belowdisplayskip}{3pt}
\setlength{\abovedisplayshortskip}{0pt}
\setlength{\belowdisplayshortskip}{3pt}

\begin{align}
G^{(k)}(\tau)
&=
A_{\mathrm{PDE}}^{(k)}(\tau)^\top A_{\mathrm{PDE}}^{(k)}(\tau)
+\lambda A_{\mathrm{C}}(\tau)^\top A_{\mathrm{C}}(\tau)
+\mu I, \\
r^{(k)}(\tau)
&=
A_{\mathrm{PDE}}^{(k)}(\tau)^\top b_{\mathrm{PDE}}(\tau)
+\lambda A_{\mathrm{C}}(\tau)^\top b_{\mathrm{C}}(\tau).
\end{align}
}
\vspace{-3mm}
The corresponding function iterate is
\[
u^{(k+1)}(z)=\phi_\theta(z)^\top w^{(k+1)}(\tau).
\]

\vspace{-7mm}
\paragraph{Fixed-point map.}
For any $v\in B_M:=\{u:\mathcal X\to\mathbb R\mid \|u\|_\infty\le M\}$, let $T_\tau(v)$ denote the solution of
\vspace{-1mm}
{
\setlength{\abovedisplayskip}{0pt}
\setlength{\belowdisplayskip}{3pt}
\setlength{\abovedisplayshortskip}{0pt}
\setlength{\belowdisplayshortskip}{3pt}

\begin{equation}
\label{eq:T_tau_definition_app}
\mathcal L_\tau[u](z)+\rho_\tau(z,v(z))\,u(z)=h(z;\tau),
\qquad z\in\mathcal X,
\end{equation}
}
with the same initial and boundary conditions as Eq.~\eqref{eq:problem}.
The Picard least-squares iteration can then be written as
\vspace{-3mm}
{
\setlength{\abovedisplayskip}{0pt}
\setlength{\belowdisplayskip}{3pt}
\setlength{\abovedisplayshortskip}{0pt}
\setlength{\belowdisplayshortskip}{3pt}

\[
u^{(k+1)}=T_\tau(u^{(k)}).
\]
}

\vspace{-7mm}
\begin{proposition}[Local convergence of Picard least-squares adaptation]
\label{prop:picard_convergence_app}

Assume that for some $M>0$:

(i)for every $v\in B_M$, the frozen operator
    $
    L_{\tau,v}[u]:=\mathcal L_\tau[u]+\rho_\tau(\cdot,v)\,u
    $
    is uniquely solvable and satisfies
    $
    \|L_{\tau,v}^{-1}\|_{\infty\to\infty}\le C_M;
    $

(ii)$\rho_\tau$ is locally Lipschitz in its third argument on $[-M,M]$, i.e.,
    \[
    |\rho_\tau(z,a)-\rho_\tau(z,b)|\le L_M|a-b|,
    \ 
    \forall z\in\mathcal X,\ \forall a,b\in[-M,M];
    \]

(iii)$T_\tau(B_M)\subseteq B_M$.

If
$
q_M:=C_ML_MM<1,
$
then $T_\tau$ is a contraction on $B_M$. Consequently,
$
u^{(k+1)}=T_\tau(u^{(k)})
$
converges to the unique fixed point $u^\star\in B_M$, with
\[
\|u^{(k)}-u^\star\|_\infty
\le
q_M^k\|u^{(0)}-u^\star\|_\infty.
\]
\end{proposition}

\vspace{-7mm}
\begin{proof}
Let $v,w\in B_M$. Subtracting the frozen problems for $T_\tau(v)$ and $T_\tau(w)$ gives
\[
L_{\tau,v}\big(T_\tau(v)-T_\tau(w)\big)
=
\big(\rho_\tau(\cdot,w)-\rho_\tau(\cdot,v)\big)\,T_\tau(w).
\]
Applying $L_{\tau,v}^{-1}$ and taking the sup norm yields
\[
\|T_\tau(v)-T_\tau(w)\|_\infty
\le
\|L_{\tau,v}^{-1}\|_{\infty\to\infty}
\,
\|\rho_\tau(\cdot,w)-\rho_\tau(\cdot,v)\|_\infty
\,
\|T_\tau(w)\|_\infty.
\]
Using assumptions (i)--(iii), we obtain
\[
\|T_\tau(v)-T_\tau(w)\|_\infty
\le
C_ML_MM\|v-w\|_\infty
=
q_M\|v-w\|_\infty.
\]
Hence $T_\tau$ is a contraction on $B_M$, and the result follows from Banach's fixed-point theorem.
\end{proof}

\vspace{-7mm}
\subsection{Time complexity and memory cost}
\label{app:complexity}
\vspace{-1mm}

For one task with $K$ nonlinear least-squares iterations, the adaptation cost for primal solve is 
\vspace{-1mm}
\[
O\!\left((N_f+N_C)\,C_{\mathrm{feat}}
\;+\;
K\Big((N_f+N_C)H^2 + H^3\Big)\right),
\]
where $C_{\mathrm{feat}}$ is the per-point cost of evaluating the task-conditioned features and the operators needed to build the least-squares system.
The dominant forward memory cost is 
\[
O\!\left(
N_{\mathrm{task}}
\big(
(N_f+N_C)H + H^2
\big)
\right).
\]
Note that these bounds are implementation-dependent: if a Woodbury formulation, iterative solver, or matrix-free strategy is used, the costs can differ.

\begin{table*}[t]
\centering
\small
\renewcommand{\arraystretch}{1.1}
\setlength{\tabcolsep}{4.5pt}
\caption{Methods comparisons.}
\label{tab:methods_comparisons}
\resizebox{1.0\linewidth}{!}{
\begin{tabular}{llll}
\toprule
Model & Loss & Test-time physics adaptation & Key differences \\
\midrule
MMoE & Data & No & Soft-routing from shared experts \\
PLE-regime & Data & No & Shared and regime-specific expert branches with learned gates \\
Soft MoE & Data & No & Soft mixture over experts \\
MMoE + JITA & Data & Yes & Soft-routing from shared experts + JITA \\
PLE-regime + JITA & Data & Yes & Shared and regime-specific expert branches with learned gates + JITA \\
Soft MoE + JITA & Data & Yes & Soft mixture over experts + JITA \\
P2INN & Data + Physics & No & Task conditioning \\
FiLM & Data + Physics & No & Feature-wise affine modulation from task parameters \\
HyperPINN & Data + Physics & No & Hypernetwork-generated task-dependent weights \\
RAML (ours) & Data & Yes & Task conditioning + JITA \\
\bottomrule
\end{tabular}
}
\vspace{-5mm}
\end{table*}

\subsection{Implementation details}
\label{app:im}

The baseline methods are compared in Table~\ref{tab:methods_comparisons}, and the benchmark configurations are shown in Table~\ref{tab:implementation_details}.
All models are implemented in JAX using double precision. RAML consists of a sinusoidal coordinate encoder, a SiLU task encoder, a nonlinear fusion network, and a task-specific linear head solved by differentiable ridge least squares. We use $H=64$ for the scalar PDE benchmarks and $H=512$ for the two-state pharmacokinetic (PK) problem. Adam is used for optimization, with a cosine learning-rate schedule and a peak learning rate of $3\times10^{-3}$ for RAML. Depending on the benchmark, training uses either a task mini-batch of four or all available training tasks. Tasks are sampled uniformly; hence, for equally sized regimes, $\pi_g$ is uniform. Collocation and constraint points are fixed for each task rather than resampled during training.

The least-squares weights are learned jointly with the network parameters. The two positive global least-squares weights are learned jointly with the network and initialized at $\alpha=10^{-2}$ and $\mu=10^{-6}$, with positivity enforced through a sigmoid-based reparameterization.
The PDE rows are scaled by $\alpha$, while $\mu$ controls ridge regularization. Gradients of the outer prediction loss are propagated through the closed-form least-squares solution and therefore jointly update the representation and these weighting parameters. Across representative trained models, $\alpha$ remains on the order of $10^{-2}$ and the ridge coefficient on the order of $10^{-7}$--$10^{-6}$.

For the nonlinear diffusion--reaction benchmark, the nonlinear least-squares branch is solved using $K=5$ unrolled Picard iterations, initialized with $u^{(0)}=0$. We use a fixed number of iterations without an additional convergence tolerance, both during training and testing. All quantitative experiments are repeated over five independent seeds, and we report the mean and standard deviation across runs. Baseline configurations are fixed across the five seeds for each benchmark.

\begin{table}[t]
\centering
\small
\caption{Summary of the main benchmark configurations. ``Train/Test'' denotes the number of tasks per regime.}
\label{tab:implementation_details}
\begin{tabular}{lcccc}
\toprule
\textbf{Benchmark} &
\textbf{Regimes} &
\textbf{Train/Test} &
\textbf{Collocation/constraint points} &
\textbf{$H$} \\
\midrule
Convection
& 2 & 10/10
& 3,200 PDE; 64 IC; 50 BC
& 64 \\
Helmholtz
& 2 & 16/16
& 4,096 PDE; 252 BC
& 64 \\
PK ODE
& 2 & 8/8
& 201 time points; 2 IC
& 512 \\
Diffusion--reaction
& 2 or 3 & 8/8
& 1,024 PDE; 124 BC
& 64 \\
\bottomrule
\end{tabular}
\end{table}

Unless otherwise stated, the ablation experiments use the same two-regime diffusion--reaction setting with eight training and eight unseen tasks per regime. For the feature-dimension ablation, only the representation width $H$ is varied; the remaining training procedure is kept unchanged.

\subsection{Computational efficiency}
\label{app:computational_efficiency}

We further evaluate the computational efficiency of RAML and the competing methods on the standard Helmholtz benchmark. All measurements are performed in double precision on a single NVIDIA A100-SXM4-80GB GPU. Wall-clock times are measured after three warm-up executions using ten synchronized repetitions, and compilation time is excluded. We report the median steady-state training time per update and test time per unseen task. The test-time measurement includes all task-specific adaptation required by each method, including the physics-constrained least-squares solve for JITA-based methods and RAML. FLOPs are estimated using the corresponding compiler/profiler and are reported for one complete training update and one unseen task. The total training FLOPs are extrapolated from the per-update estimate over 3000 training updates.

\begin{table*}[t]
\centering
\caption{Computational efficiency on the Helmholtz benchmark. FLOPs denote estimated operation counts for a complete training update and for solving one unseen task. Test cost includes all task-specific adaptation required by each method. Wall-clock measurements exclude compilation and are measured on the same NVIDIA A100-SXM4-80GB GPU after warm-up.}
\label{tab:helmholtz_efficiency}
\small
\setlength{\tabcolsep}{4pt}
\resizebox{0.99\linewidth}{!}{
\begin{tabular}{lcccccc}
\toprule
Method & Params & Train FLOPs/update & Total train FLOPs & Train step (ms) & Test FLOPs/task & Test time/task (ms) \\
\midrule
MMoE & 25.8K & 4.061e+07 & 1.218e+11 & 4.292 & 1.449e+07 & 0.255 \\
PLE & 177K & 1.392e+08 & 4.176e+11 & 10.900 & 4.642e+07 & 0.617 \\
SoftMoE & 357K & 9.472e+08 & 2.842e+12 & 40.726 & 3.485e+08 & 2.621 \\
\midrule
MMoE+JITA & 25.7K & 5.519e+08 & 1.656e+12 & 24.112 & 1.544e+08 & 1.402 \\
PLE+JITA & 177K & 1.978e+09 & 5.935e+12 & 63.576 & 5.347e+08 & 3.829 \\
SoftMoE+JITA & 357K & 1.489e+10 & 4.466e+13 & 334.697 & 4.181e+09 & 25.428 \\
\midrule
P2INN & 20.4K & 4.797e+10 & 1.439e+14 & 487.527 & 1.638e+08 & 1.174 \\
FiLM & 20.3K & 3.722e+10 & 1.117e+14 & 582.615 & 1.641e+08 & 1.396 \\
HyperPINN & 21.3K & 5.966e+10 & 1.790e+14 & 426.720 & 1.025e+08 & 1.176 \\
\midrule
P2INN+JITA & 20.4K & 7.108e+07 & 2.132e+11 & 21.140 & 3.337e+07 & 0.663 \\
FiLM+JITA & 20.3K & 1.533e+08 & 4.598e+11 & 19.622 & 5.418e+07 & 0.785 \\
HyperPINN+JITA & 25.4K & 9.345e+07 & 2.804e+11 & 11.506 & 2.192e+07 & 0.597 \\
\midrule
MMAML & 41.7K & 5.879e+08 & 1.764e+12 & 111.591 & 1.767e+08 & 2.803 \\
\midrule
DeepONet & 45.9K & 6.540e+06 & 1.962e+10 & 1.545 & 1.685e+06 & 0.199 \\
FNO & 533K & 2.298e+09 & 6.895e+12 & 3.548 & 2.410e+08 & 0.517 \\
PINO & 533K & 2.293e+09 & 6.878e+12 & 3.670 & 2.410e+08 & 0.514 \\
\midrule
\textbf{RAML} & \textbf{19.2K} & 7.635e+08 & 2.290e+12 & \textbf{7.853} & 5.503e+07 & \textbf{0.841} \\
\bottomrule
\end{tabular}
}
\end{table*}

As shown in Table~\ref{tab:helmholtz_efficiency}, RAML uses only 19.2K trainable parameters, fewer than all competing methods considered in this comparison. Despite performing an explicit task-specific physics adaptation, RAML requires only 7.853 ms per training update and 0.841 ms to adapt and evaluate an unseen task. In particular, its training update is approximately \(62\times\), \(74\times\), and \(54\times\) faster than P2INN, FiLM, and HyperPINN, respectively, and approximately \(14\times\) faster than MMAML. RAML is also substantially faster than the JITA-augmented MoE models, whose training costs increase because their larger routed representations must additionally be differentiated through the physics-constrained adaptation.

Methods that require only amortized forward prediction, such as DeepONet, FNO, PINO, and some direct MoE models, can achieve lower raw test-time latency because they do not perform an explicit test-time physics solve. Nevertheless, RAML retains a sub-millisecond task adaptation time while providing task-specific enforcement of the governing PDE and constraints. These results indicate that the improved predictive performance of RAML is not obtained through a larger parameter budget and that the additional cost of just-in-time physics adaptation remains modest on the Helmholtz benchmark.

The FLOP counts should be interpreted as approximate computational indicators rather than exact hardware operation counts. In particular, compiler/profiler coverage differs across backends, and higher-order automatic-differentiation operations may be incompletely represented in profiler estimates. For the normal-equation least-squares solvers, we additionally account analytically for the opaque dense solve kernel. Therefore, wall-clock measurements on the common hardware provide the primary practical efficiency comparison, while FLOPs serve as a complementary implementation-independent indicator.

\subsection{Helmholtz equation}

Table~\ref{tab:all_results_mae} shows the comparisons on MAE.

\begin{table*}[t]
\centering
\scriptsize
\renewcommand{\arraystretch}{1.08}
\setlength{\tabcolsep}{5pt}

\caption{MAE comparisons on the Helmholtz equation, two-compartment pharmacokinetic (PK) ODE system, and convection equation. 
Results are reported as mean $\pm$ standard deviation over five runs. All methods are trained on $A\cup B$ and evaluated on unseen tasks.}
\label{tab:all_results_mae}

\resizebox{0.98\linewidth}{!}{
\begin{tabular}{@{}llccc@{}}
\toprule
Problem & Method & Group A MAE$\downarrow$ & Group B MAE$\downarrow$ & Overall MAE$\downarrow$ \\
\midrule

\multirow{18}{*}{Helmholtz}
& MMoE
& $3.645\times10^{-2}\pm2.72\times10^{-3}$
& $3.934\times10^{-1}\pm1.34\times10^{-5}$
& $2.149\times10^{-1}\pm1.36\times10^{-3}$ \\
& PLE-regime
& $2.432\times10^{-2}\pm2.22\times10^{-3}$
& $3.410\times10^{-2}\pm2.54\times10^{-3}$
& $2.921\times10^{-2}\pm5.50\times10^{-4}$ \\
& Soft MoE
& $2.448\times10^{-2}\pm8.71\times10^{-3}$
& $2.995\times10^{-2}\pm2.06\times10^{-3}$
& $2.721\times10^{-2}\pm4.71\times10^{-3}$ \\
\cmidrule(lr){2-5}
& MMoE + JITA
& $1.448\times10^{-2}\pm3.93\times10^{-3}$
& $4.090\times10^{-1}\pm3.17\times10^{-3}$
& $2.117\times10^{-1}\pm2.97\times10^{-3}$ \\
& PLE-regime + JITA
& $1.634\times10^{-2}\pm6.07\times10^{-3}$
& $3.980\times10^{-1}\pm1.71\times10^{-3}$
& $2.072\times10^{-1}\pm3.80\times10^{-3}$ \\
& Soft MoE + JITA
& $1.891\times10^{-2}\pm6.64\times10^{-3}$
& $3.275\times10^{-2}\pm3.72\times10^{-3}$
& $2.583\times10^{-2}\pm3.24\times10^{-3}$ \\
\cmidrule(lr){2-5}
& P2INN
& $2.975\times10^{0}\pm1.10\times10^{0}$
& $4.610\times10^{0}\pm1.09\times10^{0}$
& $3.792\times10^{0}\pm8.56\times10^{-1}$ \\
& FiLM
& $5.151\times10^{-2}\pm4.31\times10^{-3}$
& $4.976\times10^{-1}\pm1.79\times10^{-1}$
& $2.746\times10^{-1}\pm8.89\times10^{-2}$ \\
& HyperPINN
& $8.289\times10^{-2}\pm1.59\times10^{-2}$
& $1.601\times10^{-1}\pm7.46\times10^{-2}$
& $1.215\times10^{-1}\pm4.25\times10^{-2}$ \\
& P2INN + JITA
& $8.032\times10^{-2}\pm2.11\times10^{-2}$
& $3.758\times10^{-1}\pm1.69\times10^{-2}$
& $2.280\times10^{-1}\pm1.66\times10^{-2}$ \\
& FiLM + JITA
& $1.378\times10^{-2}\pm9.02\times10^{-4}$
& $3.935\times10^{-1}\pm3.74\times10^{-5}$
& $2.036\times10^{-1}\pm4.66\times10^{-4}$ \\
& HyperPINN + JITA
& $7.947\times10^{-3}\pm9.73\times10^{-4}$
& $3.939\times10^{-1}\pm2.22\times10^{-4}$
& $2.009\times10^{-1}\pm5.20\times10^{-4}$ \\
\cmidrule(lr){2-5}
& DeepONet
& $1.689\times10^{-1}\pm9.62\times10^{-3}$
& $3.938\times10^{-1}\pm3.28\times10^{-4}$
& $2.813\times10^{-1}\pm4.85\times10^{-3}$ \\
& FNO
& $1.277\times10^{-1}\pm3.33\times10^{-2}$
& $1.521\times10^{-1}\pm4.12\times10^{-2}$
& $1.399\times10^{-1}\pm3.00\times10^{-2}$ \\
& PINO
& $6.263\times10^{-1}\pm2.37\times10^{-1}$
& $3.197\times10^{-1}\pm1.08\times10^{-1}$
& $4.730\times10^{-1}\pm1.18\times10^{-1}$ \\
& MMAML
& $1.813\times10^{-1}\pm5.03\times10^{-2}$
& $3.946\times10^{-1}\pm1.31\times10^{-2}$
& $2.880\times10^{-1}\pm2.40\times10^{-2}$ \\
& Oracle-routing MoE
& $1.343\times10^{-1}\pm1.43\times10^{-1}$
& $1.040\times10^{-2}\pm9.00\times10^{-3}$
& $7.233\times10^{-2}\pm6.99\times10^{-2}$ \\
& RAML (ours)
& -- & -- & -- \\
\midrule

\multirow{18}{*}{PK ODE}
& MMoE
& $1.337\times10^{0}\pm1.87\times10^{-1}$
& $7.424\times10^{0}\pm5.69\times10^{0}$
& $4.380\times10^{0}\pm2.76\times10^{0}$ \\
& PLE-regime
& $2.071\times10^{0}\pm4.13\times10^{-1}$
& $3.319\times10^{0}\pm2.21\times10^{0}$
& $2.695\times10^{0}\pm1.21\times10^{0}$ \\
& Soft MoE
& $1.520\times10^{0}\pm2.12\times10^{-1}$
& $2.285\times10^{0}\pm8.51\times10^{-2}$
& $1.902\times10^{0}\pm1.25\times10^{-1}$ \\
\cmidrule(lr){2-5}
& MMoE + JITA
& $1.145\times10^{-2}\pm2.10\times10^{-3}$
& $6.584\times10^{-2}\pm1.72\times10^{-2}$
& $3.865\times10^{-2}\pm8.49\times10^{-3}$ \\
& PLE-regime + JITA
& $1.678\times10^{-3}\pm2.39\times10^{-4}$
& $1.171\times10^{-1}\pm2.95\times10^{-2}$
& $5.940\times10^{-2}\pm1.48\times10^{-2}$ \\
& Soft MoE + JITA
& $1.318\times10^{-2}\pm1.51\times10^{-2}$
& $2.103\times10^{-1}\pm1.92\times10^{-1}$
& $1.117\times10^{-1}\pm1.02\times10^{-1}$ \\
\cmidrule(lr){2-5}
& P2INN
& $3.034\times10^{0}\pm3.28\times10^{-1}$
& $2.830\times10^{0}\pm2.19\times10^{-1}$
& $2.932\times10^{0}\pm2.68\times10^{-1}$ \\
& FiLM
& $3.044\times10^{0}\pm5.79\times10^{-1}$
& $9.492\times10^{0}\pm4.82\times10^{0}$
& $6.268\times10^{0}\pm2.23\times10^{0}$ \\
& HyperPINN
& $2.316\times10^{0}\pm7.16\times10^{-3}$
& $3.223\times10^{0}\pm1.99\times10^{-1}$
& $2.769\times10^{0}\pm1.01\times10^{-1}$ \\
& P2INN + JITA
& $1.666\times10^{-2}\pm5.91\times10^{-3}$
& $7.802\times10^{-2}\pm4.53\times10^{-2}$
& $4.734\times10^{-2}\pm2.44\times10^{-2}$ \\
& FiLM + JITA
& $1.217\times10^{-3}\pm1.58\times10^{-3}$
& $4.134\times10^{-1}\pm3.89\times10^{-1}$
& $2.073\times10^{-1}\pm1.95\times10^{-1}$ \\
& HyperPINN + JITA
& $1.473\times10^{-3}\pm2.21\times10^{-4}$
& $1.110\times10^{-1}\pm1.84\times10^{-2}$
& $5.622\times10^{-2}\pm9.24\times10^{-3}$ \\
\cmidrule(lr){2-5}
& DeepONet
& $2.298\times10^{0}\pm1.13\times10^{-1}$
& $5.642\times10^{0}\pm1.33\times10^{0}$
& $3.970\times10^{0}\pm6.47\times10^{-1}$ \\
& FNO
& $3.137\times10^{0}\pm6.08\times10^{-1}$
& $7.802\times10^{0}\pm2.54\times10^{0}$
& $5.469\times10^{0}\pm1.29\times10^{0}$ \\
& PINO
& $4.446\times10^{0}\pm5.31\times10^{-1}$
& $5.713\times10^{0}\pm1.60\times10^{0}$
& $5.079\times10^{0}\pm9.93\times10^{-1}$ \\
& MMAML
& $5.108\times10^{0}\pm1.49\times10^{-1}$
& $7.556\times10^{0}\pm1.98\times10^{0}$
& $6.332\times10^{0}\pm9.62\times10^{-1}$ \\
& Oracle-routing MoE
& $5.285\times10^{-3}\pm5.23\times10^{-4}$ \
& $6.712\times10^{-2}\pm4.63\times10^{-2}$
& $3.620\times10^{-2}\pm2.32\times10^{-2}$ \\
& RAML (ours)
& \bm{$4.785\times10^{-4}\pm7.33\times10^{-5}$}
& \bm{$3.155\times10^{-2}\pm1.54\times10^{-2}$}
& \bm{$1.601\times10^{-2}\pm7.74\times10^{-3}$} \\
\midrule

\multirow{18}{*}{Convection}
& MMoE
& $2.353\times10^{-1}\pm3.55\times10^{-3}$
& $5.344\times10^{-1}\pm7.83\times10^{-2}$
& $3.848\times10^{-1}\pm4.02\times10^{-2}$ \\
& PLE-regime
& $1.140\times10^{-1}\pm3.66\times10^{-2}$
& $2.102\times10^{-1}\pm5.17\times10^{-3}$
& $1.621\times10^{-1}\pm1.77\times10^{-2}$ \\
& Soft MoE
& $1.035\times10^{-1}\pm6.47\times10^{-3}$
& $5.010\times10^{-2}\pm3.68\times10^{-3}$
& $7.679\times10^{-2}\pm4.08\times10^{-3}$ \\
\cmidrule(lr){2-5}
& MMoE + JITA
& $5.329\times10^{-2}\pm2.08\times10^{-3}$
& $5.090\times10^{-1}\pm2.27\times10^{-2}$
& $2.811\times10^{-1}\pm1.08\times10^{-2}$ \\
& PLE-regime + JITA
& $5.040\times10^{-2}\pm3.09\times10^{-3}$
& $1.245\times10^{-2}\pm3.38\times10^{-3}$
& $3.143\times10^{-2}\pm2.95\times10^{-3}$ \\
& Soft MoE + JITA
& $6.193\times10^{-2}\pm6.93\times10^{-3}$
& $1.728\times10^{-2}\pm2.52\times10^{-3}$
& $3.961\times10^{-2}\pm3.94\times10^{-3}$ \\
\cmidrule(lr){2-5}
& P2INN
& $2.182\times10^{-1}\pm1.74\times10^{-2}$
& $2.722\times10^{-1}\pm5.94\times10^{-2}$
& $2.452\times10^{-1}\pm2.55\times10^{-2}$ \\
& FiLM
& $1.322\times10^{-1}\pm2.15\times10^{-2}$
& $2.095\times10^{-1}\pm9.27\times10^{-3}$
& $1.708\times10^{-1}\pm1.44\times10^{-2}$ \\
& HyperPINN
& $2.479\times10^{-1}\pm3.61\times10^{-3}$
& $4.081\times10^{-1}\pm7.61\times10^{-2}$
& $3.280\times10^{-1}\pm3.85\times10^{-2}$ \\
& P2INN + JITA
& $3.049\times10^{-2}\pm5.28\times10^{-3}$
& $1.134\times10^{-2}\pm2.47\times10^{-3}$
& $2.092\times10^{-2}\pm3.73\times10^{-3}$ \\
& FiLM + JITA
& \bm{$8.069\times10^{-3}\pm1.94\times10^{-3}$}
& \bm{$4.776\times10^{-4}\pm1.05\times10^{-4}$}
& \bm{$4.273\times10^{-3}\pm9.45\times10^{-4}$} \\
& HyperPINN + JITA
& $1.466\times10^{-1}\pm1.69\times10^{-2}$
& $1.093\times10^{-2}\pm1.29\times10^{-3}$
& $7.876\times10^{-2}\pm7.83\times10^{-3}$ \\
\cmidrule(lr){2-5}
& DeepONet
& $2.509\times10^{-1}\pm2.26\times10^{-3}$
& $5.873\times10^{-1}\pm1.54\times10^{-2}$
& $4.191\times10^{-1}\pm8.05\times10^{-3}$ \\
& FNO
& $2.206\times10^{-1}\pm1.79\times10^{-2}$
& $3.575\times10^{-1}\pm3.91\times10^{-2}$
& $2.891\times10^{-1}\pm2.60\times10^{-2}$ \\
& PINO
& $2.539\times10^{-1}\pm2.62\times10^{-3}$
& $5.651\times10^{-1}\pm3.65\times10^{-2}$
& $4.095\times10^{-1}\pm1.72\times10^{-2}$ \\
& MMAML
& $1.825\times10^{-1}\pm6.50\times10^{-2}$
& $5.879\times10^{-2}\pm1.52\times10^{-2}$
& $1.206\times10^{-1}\pm3.46\times10^{-2}$ \\
& Oracle-routing MoE
& $1.603\times10^{-1}\pm1.65\times10^{-2}$
& $5.651\times10^{-1}\pm5.61\times10^{-3}$
& $3.627\times10^{-1}\pm1.04\times10^{-2}$ \\
& RAML (ours)
& $1.042\times10^{-1}\pm1.97\times10^{-2}$
& $1.242\times10^{-2}\pm1.88\times10^{-3}$
& $5.833\times10^{-2}\pm9.17\times10^{-3}$ \\
\bottomrule
\end{tabular}
}
\vspace{-3mm}
\end{table*}

\subsection{Two-compartment pharmacokinetic (PK) ODE system}

Table~\ref{tab:all_results_mae} shows the comparisons on MAE.

\subsection{Convection equation}

Table~\ref{tab:all_results_mae} shows the comparisons on MAE.

\subsection{Three-regime 6D parametric diffusion-reaction equation}

Table~\ref{tab:6d_3regimes_mae} shows the comparisons on MAE.

\begin{table*}[t]
\centering
\caption{MAE comparisons on 3-regime 6D parametric diffusion-reaction equation.}
\label{tab:6d_3regimes_mae}
\small
\setlength{\tabcolsep}{5pt}
\resizebox{0.99\linewidth}{!}{
\begin{tabular}{lcccc}
\toprule
Method
& Regime A MAE
& Regime B MAE
& Regime C MAE
& Overall MAE \\
\midrule

MMoE
& $4.302\times10^{-2} \pm 1.24\times10^{-2}$
& $5.204\times10^{-2} \pm 6.73\times10^{-3}$
& $1.127\times10^{-1} \pm 1.52\times10^{-2}$
& $6.927\times10^{-2} \pm 7.95\times10^{-3}$ \\

PLE-regime
& $6.826\times10^{-2} \pm 7.55\times10^{-3}$
& $3.416\times10^{-2} \pm 2.68\times10^{-3}$
& $5.694\times10^{-2} \pm 9.69\times10^{-3}$
& $5.312\times10^{-2} \pm 3.62\times10^{-3}$ \\

SoftMoE
& $5.312\times10^{-2} \pm 9.13\times10^{-3}$
& $4.582\times10^{-2} \pm 4.71\times10^{-3}$
& $4.755\times10^{-2} \pm 8.90\times10^{-3}$
& $4.883\times10^{-2} \pm 4.90\times10^{-3}$ \\

\midrule

MMoE+JITA
& $2.247\times10^{-3} \pm 4.12\times10^{-4}$
& $7.669\times10^{-2} \pm 2.66\times10^{-2}$
& $7.254\times10^{-1} \pm 1.03\times10^{-1}$
& $2.681\times10^{-1} \pm 3.66\times10^{-2}$ \\

PLE+JITA
& $2.542\times10^{-2} \pm 1.59\times10^{-2}$
& $3.405\times10^{-1} \pm 8.84\times10^{-2}$
& $6.407\times10^{-1} \pm 3.22\times10^{-1}$
& $3.355\times10^{-1} \pm 1.39\times10^{-1}$ \\

SoftMoE+JITA
& $1.238\times10^{-2} \pm 1.37\times10^{-3}$
& $5.833\times10^{-2} \pm 4.00\times10^{-2}$
& $4.383\times10^{-2} \pm 9.71\times10^{-3}$
& $3.818\times10^{-2} \pm 1.53\times10^{-2}$ \\

\midrule

P2INN
& $1.527\times10^{-1} \pm 4.93\times10^{-2}$
& $3.970\times10^{-1} \pm 1.21\times10^{-1}$
& $4.561\times10^{-1} \pm 7.01\times10^{-2}$
& $3.352\times10^{-1} \pm 6.08\times10^{-2}$ \\

FiLM
& $4.387\times10^{-2} \pm 1.04\times10^{-2}$
& $2.866\times10^{-2} \pm 5.70\times10^{-3}$
& $3.301\times10^{-2} \pm 5.05\times10^{-3}$
& $3.518\times10^{-2} \pm 6.60\times10^{-3}$ \\

HyperPINN
& $4.641\times10^{-2} \pm 1.03\times10^{-2}$
& $5.208\times10^{-2} \pm 7.88\times10^{-3}$
& $6.476\times10^{-2} \pm 5.94\times10^{-3}$
& $5.442\times10^{-2} \pm 4.94\times10^{-3}$ \\

\midrule

P2INN+JITA
& $1.953\times10^{-1} \pm 1.36\times10^{-1}$
& $1.483\times10^{0} \pm 9.85\times10^{-1}$
& $1.449\times10^{0} \pm 6.00\times10^{-1}$
& $1.042\times10^{0} \pm 5.60\times10^{-1}$ \\

FiLM+JITA
& $1.762\times10^{-3} \pm 2.84\times10^{-4}$
& $3.462\times10^{-2} \pm 3.80\times10^{-3}$
& $7.816\times10^{-1} \pm 4.06\times10^{-1}$
& $2.727\times10^{-1} \pm 1.34\times10^{-1}$ \\

HyperPINN+JITA
& $8.879\times10^{-4} \pm 4.14\times10^{-4}$
& $1.012\times10^{-2} \pm 1.82\times10^{-3}$
& $6.986\times10^{-2} \pm 2.47\times10^{-2}$
& $2.695\times10^{-2} \pm 8.47\times10^{-3}$ \\

\midrule

DeepONet
& $2.238\times10^{-2} \pm 6.13\times10^{-3}$
& $4.860\times10^{-2} \pm 4.75\times10^{-3}$
& $1.796\times10^{-1} \pm 2.16\times10^{-2}$
& $8.352\times10^{-2} \pm 9.54\times10^{-3}$ \\

FNO
& $1.371\times10^{-1} \pm 1.91\times10^{-2}$
& $2.342\times10^{-1} \pm 4.76\times10^{-2}$
& $2.794\times10^{-1} \pm 6.33\times10^{-2}$
& $2.169\times10^{-1} \pm 4.02\times10^{-2}$ \\

PINO
& $1.778\times10^{-1} \pm 1.03\times10^{-2}$
& $3.294\times10^{-1} \pm 1.15\times10^{-2}$
& $7.358\times10^{-1} \pm 3.08\times10^{-1}$
& $4.143\times10^{-1} \pm 1.04\times10^{-1}$ \\

MMAML
& $3.840\times10^{-2} \pm 6.34\times10^{-3}$
& $4.704\times10^{-2} \pm 4.02\times10^{-3}$
& $1.010\times10^{-1} \pm 1.13\times10^{-2}$
& $6.216\times10^{-2} \pm 2.21\times10^{-3}$ \\

\midrule

Oracle-routing MoE
& $3.434\times10^{-4} \pm 3.09\times10^{-5}$
& $1.088\times10^{-2} \pm 4.15\times10^{-4}$
& $5.220\times10^{-2} \pm 2.08\times10^{-3}$
& $2.114\times10^{-2} \pm 8.26\times10^{-4}$ \\

\midrule

RAML (ours)
& $\mathbf{2.982\times10^{-4} \pm 6.90\times10^{-5}}$
& $\mathbf{1.600\times10^{-3} \pm 2.30\times10^{-4}}$
& $\mathbf{6.820\times10^{-3} \pm 1.01\times10^{-3}}$
& $\mathbf{2.906\times10^{-3} \pm 4.29\times10^{-4}}$ \\

\bottomrule
\end{tabular}
}
\end{table*}

\subsection{Generalization across continuous and overlapping regimes}

Table~\ref{tab:helmholtz_continuous_mae} shows the helmholtz continuous comparisons on MAE, and Table~\ref{tab:helmholtz_continuous_overlap_mae} shows the helmholtz overlapping comparisons on MAE.

\begin{table*}[t]
\centering
\caption{MAE performance on the continuous Helmholtz benchmark.
Results are reported for the A-like, transition, and B-like regions, as well as overall performance.
Results are MAE mean $\pm$ standard deviation over five runs.}
\label{tab:helmholtz_continuous_mae}
\small
\setlength{\tabcolsep}{5pt}
\resizebox{0.99\linewidth}{!}{
\begin{tabular}{lcccc}
\toprule
Method
& A-like MAE
& Transition MAE
& B-like MAE
& Overall MAE \\
\midrule

MMoE
& $9.977\times10^{-2} \pm 1.25\times10^{-2}$
& $2.045\times10^{-1} \pm 2.88\times10^{-3}$
& $3.271\times10^{-1} \pm 7.63\times10^{-4}$
& $2.113\times10^{-1} \pm 5.65\times10^{-3}$ \\

PLE
& $4.909\times10^{-2} \pm 2.54\times10^{-2}$
& $1.216\times10^{-1} \pm 7.00\times10^{-2}$
& $1.250\times10^{-1} \pm 9.18\times10^{-2}$
& $9.528\times10^{-2} \pm 5.90\times10^{-2}$ \\

SoftMoE
& $5.503\times10^{-3} \pm 9.74\times10^{-4}$
& $3.246\times10^{-2} \pm 7.32\times10^{-3}$
& $6.045\times10^{-3} \pm 1.17\times10^{-3}$
& $1.213\times10^{-2} \pm 2.39\times10^{-3}$ \\

\midrule

MMoE+JITA
& $7.343\times10^{-2} \pm 2.47\times10^{-4}$
& $1.986\times10^{-1} \pm 3.61\times10^{-4}$
& $3.273\times10^{-1} \pm 6.12\times10^{-4}$
& $1.999\times10^{-1} \pm 3.09\times10^{-4}$ \\

PLE+JITA
& $7.327\times10^{-2} \pm 8.18\times10^{-4}$
& $1.995\times10^{-1} \pm 2.73\times10^{-4}$
& $3.271\times10^{-1} \pm 9.13\times10^{-4}$
& $2.000\times10^{-1} \pm 6.06\times10^{-4}$ \\

SoftMoE+JITA
& $6.214\times10^{-3} \pm 1.10\times10^{-3}$
& $4.917\times10^{-2} \pm 1.23\times10^{-2}$
& $7.697\times10^{-3} \pm 1.35\times10^{-3}$
& $1.701\times10^{-2} \pm 3.44\times10^{-3}$ \\

\midrule

P2INN
& $2.634\times10^{0} \pm 1.85\times10^{0}$
& $2.740\times10^{0} \pm 1.78\times10^{0}$
& $2.814\times10^{0} \pm 1.78\times10^{0}$
& $2.728\times10^{0} \pm 1.80\times10^{0}$ \\

FiLM
& $6.115\times10^{-1} \pm 1.56\times10^{-1}$
& $6.088\times10^{-1} \pm 2.20\times10^{-1}$
& $6.402\times10^{-1} \pm 2.25\times10^{-1}$
& $6.218\times10^{-1} \pm 1.97\times10^{-1}$ \\

HyperPINN
& $2.468\times10^{-1} \pm 1.87\times10^{-2}$
& $2.137\times10^{-1} \pm 4.93\times10^{-2}$
& $3.496\times10^{-1} \pm 7.74\times10^{-2}$
& $2.781\times10^{-1} \pm 4.32\times10^{-2}$ \\

\midrule

P2INN+JITA
& $1.127\times10^{-1} \pm 8.32\times10^{-3}$
& $2.658\times10^{-1} \pm 1.14\times10^{-2}$
& $3.093\times10^{-1} \pm 6.31\times10^{-3}$
& $2.241\times10^{-1} \pm 5.01\times10^{-3}$ \\

FiLM+JITA
& $7.077\times10^{-2} \pm 2.66\times10^{-4}$
& $1.968\times10^{-1} \pm 1.04\times10^{-4}$
& $3.244\times10^{-1} \pm 1.91\times10^{-4}$
& $1.974\times10^{-1} \pm 1.33\times10^{-4}$ \\

HyperPINN+JITA
& $7.040\times10^{-2} \pm 2.51\times10^{-4}$
& $1.967\times10^{-1} \pm 2.35\times10^{-5}$
& $3.245\times10^{-1} \pm 6.67\times10^{-5}$
& $1.973\times10^{-1} \pm 8.04\times10^{-5}$ \\

\midrule

DeepONet
& $1.612\times10^{-1} \pm 1.06\times10^{-2}$
& $2.197\times10^{-1} \pm 3.06\times10^{-3}$
& $3.289\times10^{-1} \pm 5.21\times10^{-4}$
& $2.390\times10^{-1} \pm 4.98\times10^{-3}$ \\

FNO
& $1.410\times10^{-1} \pm 1.84\times10^{-2}$
& $2.454\times10^{-1} \pm 1.49\times10^{-2}$
& $1.336\times10^{-1} \pm 3.63\times10^{-2}$
& $1.631\times10^{-1} \pm 1.93\times10^{-2}$ \\

PINO
& $3.211\times10^{-1} \pm 5.04\times10^{-2}$
& $3.305\times10^{-1} \pm 1.46\times10^{-1}$
& $5.259\times10^{-1} \pm 6.10\times10^{-1}$
& $4.013\times10^{-1} \pm 2.69\times10^{-1}$ \\

MMAML
& $1.264\times10^{-1} \pm 2.19\times10^{-2}$
& $2.163\times10^{-1} \pm 9.66\times10^{-3}$
& $3.196\times10^{-1} \pm 4.27\times10^{-3}$
& $2.214\times10^{-1} \pm 1.09\times10^{-2}$ \\

\midrule

\textbf{RAML}
& $\mathbf{1.123\times10^{-3} \pm 5.56\times10^{-4}}$
& $\mathbf{1.134\times10^{-3} \pm 4.70\times10^{-4}}$
& $\mathbf{1.438\times10^{-3} \pm 4.43\times10^{-4}}$
& $\mathbf{1.246\times10^{-3} \pm 4.52\times10^{-4}}$ \\

\bottomrule
\end{tabular}
}
\end{table*}

\begin{table*}[t]
\centering
\caption{MAE performance on the continuous Helmholtz benchmark with overlapping
training distributions. The two task groups occupy $\gamma\in[0,0.6]$ and
$\gamma\in[0.4,1]$, respectively, producing an overlapping region
$\gamma\in[0.4,0.6]$.
Results are MAE mean $\pm$ standard deviation over five runs.}
\label{tab:helmholtz_continuous_overlap_mae}
\small
\setlength{\tabcolsep}{5pt}
\resizebox{0.99\linewidth}{!}{
\begin{tabular}{lcccc}
\toprule
Method
& A-only MAE
& Overlap MAE
& B-only MAE
& Overall MAE \\
\midrule

MMoE
& $1.081\times10^{-1} \pm 1.95\times10^{-2}$
& $2.050\times10^{-1} \pm 4.58\times10^{-3}$
& $3.269\times10^{-1} \pm 9.67\times10^{-4}$
& $2.145\times10^{-1} \pm 8.88\times10^{-3}$ \\

PLE
& $4.141\times10^{-2} \pm 1.85\times10^{-2}$
& $8.006\times10^{-2} \pm 6.06\times10^{-2}$
& $1.227\times10^{-1} \pm 1.05\times10^{-1}$
& $8.157\times10^{-2} \pm 6.02\times10^{-2}$ \\

SoftMoE
& $7.066\times10^{-3} \pm 2.05\times10^{-3}$
& $6.377\times10^{-3} \pm 1.94\times10^{-3}$
& $7.675\times10^{-3} \pm 3.20\times10^{-3}$
& $7.134\times10^{-3} \pm 2.45\times10^{-3}$ \\

\midrule

MMoE+JITA
& $7.476\times10^{-2} \pm 6.48\times10^{-4}$
& $1.981\times10^{-1} \pm 2.54\times10^{-4}$
& $3.275\times10^{-1} \pm 6.71\times10^{-4}$
& $2.004\times10^{-1} \pm 3.68\times10^{-4}$ \\

PLE+JITA
& $7.399\times10^{-2} \pm 6.15\times10^{-4}$
& $1.980\times10^{-1} \pm 2.62\times10^{-4}$
& $3.281\times10^{-1} \pm 6.58\times10^{-4}$
& $2.003\times10^{-1} \pm 4.92\times10^{-4}$ \\

SoftMoE+JITA
& $5.699\times10^{-3} \pm 7.34\times10^{-4}$
& $8.131\times10^{-3} \pm 2.01\times10^{-3}$
& $8.781\times10^{-3} \pm 1.91\times10^{-3}$
& $7.452\times10^{-3} \pm 1.34\times10^{-3}$ \\

\midrule

P2INN
& $2.636\times10^{0} \pm 1.11\times10^{0}$
& $2.709\times10^{0} \pm 1.16\times10^{0}$
& $2.770\times10^{0} \pm 1.18\times10^{0}$
& $2.704\times10^{0} \pm 1.14\times10^{0}$ \\

FiLM
& $6.472\times10^{-1} \pm 1.34\times10^{-1}$
& $6.317\times10^{-1} \pm 9.59\times10^{-2}$
& $6.376\times10^{-1} \pm 9.56\times10^{-2}$
& $6.399\times10^{-1} \pm 9.58\times10^{-2}$ \\

HyperPINN
& $2.648\times10^{-1} \pm 5.93\times10^{-2}$
& $2.440\times10^{-1} \pm 8.51\times10^{-2}$
& $3.927\times10^{-1} \pm 1.15\times10^{-1}$
& $3.086\times10^{-1} \pm 7.25\times10^{-2}$ \\

\midrule

P2INN+JITA
& $1.721\times10^{-1} \pm 4.25\times10^{-2}$
& $2.217\times10^{-1} \pm 2.73\times10^{-2}$
& $3.154\times10^{-1} \pm 1.10\times10^{-2}$
& $2.385\times10^{-1} \pm 2.57\times10^{-2}$ \\

FiLM+JITA
& $7.094\times10^{-2} \pm 3.00\times10^{-4}$
& $1.966\times10^{-1} \pm 5.67\times10^{-5}$
& $3.243\times10^{-1} \pm 7.57\times10^{-5}$
& $1.974\times10^{-1} \pm 1.27\times10^{-4}$ \\

HyperPINN+JITA
& $7.055\times10^{-2} \pm 2.96\times10^{-4}$
& $1.967\times10^{-1} \pm 3.29\times10^{-5}$
& $3.247\times10^{-1} \pm 7.23\times10^{-5}$
& $1.974\times10^{-1} \pm 1.39\times10^{-4}$ \\

\midrule

DeepONet
& $1.608\times10^{-1} \pm 1.07\times10^{-2}$
& $2.192\times10^{-1} \pm 3.10\times10^{-3}$
& $3.286\times10^{-1} \pm 5.72\times10^{-4}$
& $2.386\times10^{-1} \pm 5.02\times10^{-3}$ \\

FNO
& $1.181\times10^{-1} \pm 3.76\times10^{-2}$
& $1.423\times10^{-1} \pm 5.10\times10^{-2}$
& $1.265\times10^{-1} \pm 2.95\times10^{-2}$
& $1.271\times10^{-1} \pm 3.61\times10^{-2}$ \\

PINO
& $8.135\times10^{-1} \pm 4.69\times10^{-1}$
& $1.079\times10^{0} \pm 9.19\times10^{-1}$
& $1.448\times10^{0} \pm 1.38\times10^{0}$
& $1.119\times10^{0} \pm 9.19\times10^{-1}$ \\

MMAML
& $1.304\times10^{-1} \pm 1.30\times10^{-2}$
& $2.093\times10^{-1} \pm 7.40\times10^{-3}$
& $3.205\times10^{-1} \pm 5.59\times10^{-3}$
& $2.216\times10^{-1} \pm 7.13\times10^{-3}$ \\

\midrule

\textbf{RAML}
& $\mathbf{1.030\times10^{-3} \pm 3.53\times10^{-4}}$
& $\mathbf{9.539\times10^{-4} \pm 2.91\times10^{-4}}$
& $\mathbf{1.496\times10^{-3} \pm 4.52\times10^{-4}}$
& $\mathbf{1.190\times10^{-3} \pm 3.58\times10^{-4}}$ \\

\bottomrule
\end{tabular}
}
\end{table*}




\end{appendices}

\clearpage
\bibliography{sn-bibliography}

\end{document}